\documentclass[10pt]{article}
\PassOptionsToPackage{nopatch=footnote}{microtype}
\usepackage{colab}
\usepackage[normalem]{ulem}

\usepackage{amsmath,amsfonts,bm}

\def\eqref#1{equation~\ref{#1}}

\def\1{\bm{1}}

\DeclareMathAlphabet{\mathsfit}{\encodingdefault}{\sfdefault}{m}{sl}
\SetMathAlphabet{\mathsfit}{bold}{\encodingdefault}{\sfdefault}{bx}{n}

\makeatletter
\ifdefined\Gread@transgrouptrue
  \let\Gread@transgrouptrue\Gread@transgroupfalse
\fi
\makeatother

\title{AnySpaceTime: Feed-Forward Spacetime Novel View Synthesis from Arbitrary Observations}
\author{%
  \textbf{Qingshan Li}$^{1,*}$ \quad
  \textbf{Wenbo Li}$^{2,*}$ \quad
  \textbf{King Man Tam}$^{3}$ \quad
  \textbf{Bohao Zhang}$^{1}$ \\[3pt]
  \textbf{Mingde Yao}$^{2}$ \quad
  \textbf{Wenge Rong}$^{1}$ \quad
  \textbf{Si Liu}$^{1,\dagger}$ \quad
  \textbf{Linjiang Huang}$^{1,\dagger}$ \\[6pt]
  {\normalsize $^{1}$Beihang University \quad
  $^{2}$The Chinese University of Hong Kong \quad
  $^{3}$Institute of Science Tokyo} \\[3pt]
  {\small $^{*}$Equal contribution. \quad
  $^{\dagger}$Corresponding authors: Linjiang Huang and Si Liu.} \\[2pt]
  {\small\texttt{\{castlepeak, ljhuang\}@buaa.edu.cn, wenboli@link.cuhk.edu.hk}}%
}
\hypersetup{
  pdftitle={AnySpaceTime: Feed-Forward Spacetime Novel View Synthesis from Arbitrary Observations},
  pdfauthor={Qingshan Li, Wenbo Li, King Man Tam, Bohao Zhang, Mingde Yao, Wenge Rong, Si Liu, Linjiang Huang}
}

\colabrunningtitle{AnySpaceTime: Feed-Forward Spacetime Novel View Synthesis}
\colabdate{}
\paperurl{https://robotpeak.github.io/AnySpaceTime/}
\githuburl{https://github.com/RobotPeak/AnySpaceTime}
\huggingfaceurl{https://huggingface.co/CastlePeak/AnySpaceTime}

\begin{document}
\vspace*{-\baselineskip}
\maketitle
\enlargethispage{\baselineskip}
\vspace{-0.8\baselineskip}
\noindent\begin{minipage}{\linewidth}
  \captionsetup{type=figure}
  \centering
  \includegraphics[width=\linewidth]{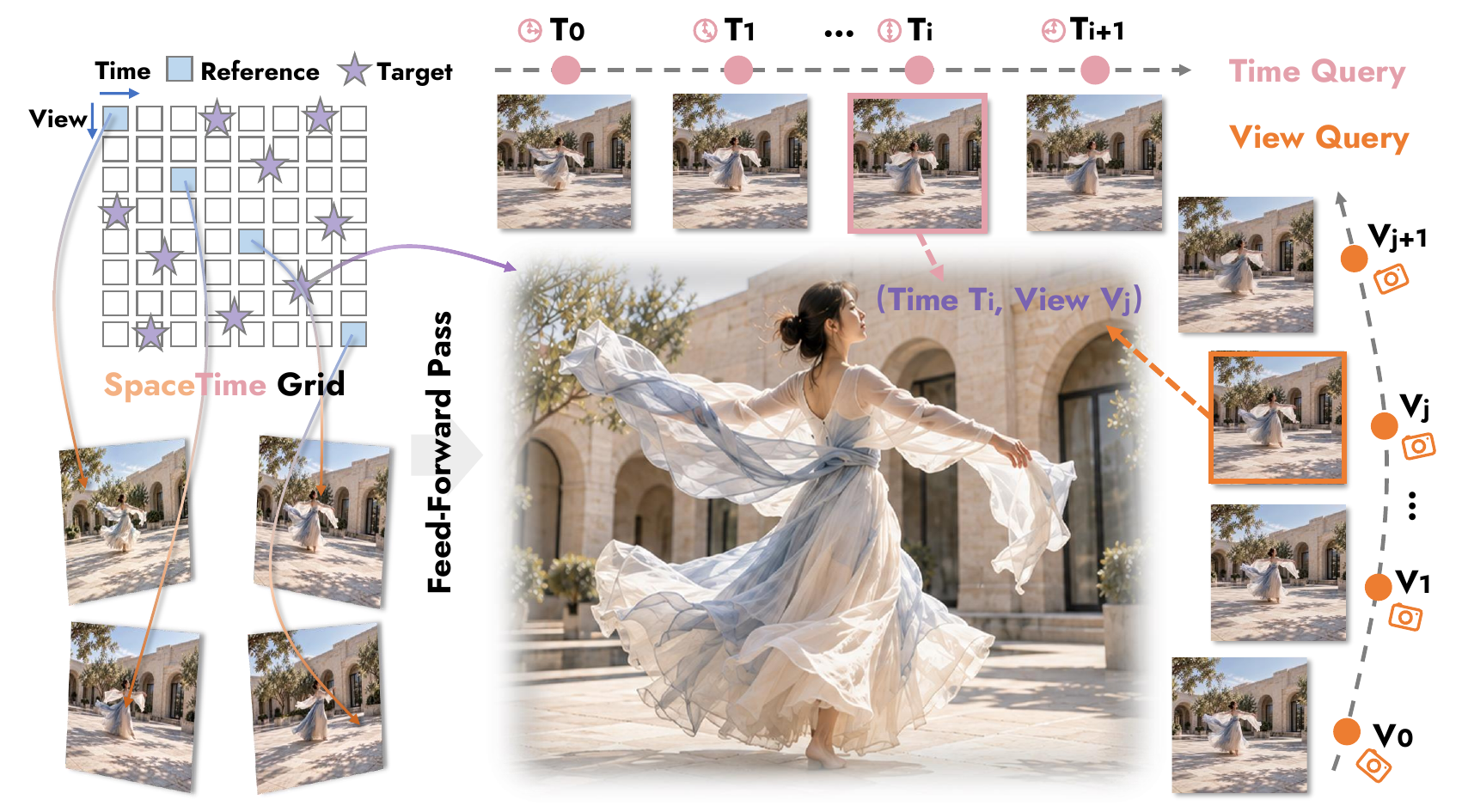}
  \caption{\textbf{AnySpaceTime provides a unified framework for spacetime novel view synthesis from arbitrary observations.} Given reference observations arbitrarily distributed across time and viewpoint, together with their timestamps and camera parameters, AnySpaceTime synthesizes a queried target image in a single feed-forward pass. \textbf{The target time and viewpoint are specified independently}, as illustrated by the query at ($T_i$, $V_j$). }
  \label{fig:teaser}
\end{minipage}\par
\medskip

\begin{colababstract}

    Space-time novel view synthesis (NVS) aims to render dynamic scenes at arbitrary viewpoints and timestamps. However, existing feed-forward dynamic NVS methods predominantly rely on explicit 4D representations and are often tailored to specific capture setups (e.g., monocular videos or synchronized rigs), whereas latent-based method remains largely confined to static scenes.
    In this paper, we propose \textbf{AnySpaceTime}, a unified latent-based feed-forward framework jointly trained across diverse capture interfaces to synthesize novel views from arbitrary posed, timestamped observations. Our design stems from a key observation: under mixed-time inputs, a pretrained static NVS latent space preserves static scene structure and source-anchored dynamic states while exhibiting low-rank temporal variations. Retaining this pretrained backbone for strong 3D priors, we introduce a lightweight motion branch that factorizes target-time latent residuals into scene-shared motion bases and source-local coefficients, and render the updated latents from the target pose via a LoRA-adapted decoder. Trained solely with RGB supervision, AnySpaceTime requires no fixed camera layouts, synchronized or contiguous frames, or auxiliary annotations (e.g., depth, optical flow, or 3D motion). Across monocular, synchronous, and asynchronous multi-view benchmarks, a single unified model generalizes to unseen scenes and irregular observations, outperforming dynamic NVS baselines while preserving static NVS quality.
    \par\medskip
    \colablinks
\end{colababstract}

\vspace{2em}
\section{Introduction}
\label{sec:introduction}

Feed-forward novel view synthesis (NVS) renders unseen scenes from new viewpoints without per-scene optimization. Existing methods generally follow two paradigms: predicting explicit 3D primitives~\citep{pixelsplat,mvsplat} or rendering target views directly from latent scene representations~\citep{jin2025lvsm,szymanowicz2026lagernvs}. In the dynamic domain, existing feed-forward methods predominantly build upon explicit 3D Gaussian representations~\citep{btimer,lin2026movies,yang2025storm,shi2026unisplat}.
These methods typically require specialized architectures and explicitmotion or deformation models, and are often designed for a particular capture setup, such as monocular video or synchronized multi-camera input.
By contrast, latent-based feed-forward models encode scenes as unstructured sets of visual tokens and use attention to render new views directly~\citep{srt,szymanowicz2026lagernvs}. This design offers compelling advantages in architectural simplicity, data scalability, and native flexibility~\citep{jin2025lvsm}. Despite these strengths, latent-based feed-forward methods have remained largely confined to static scenes~\citep{kulhanek2022viewformer,rayzer,prestel2026rayder}, leaving a unified paradigm for dynamic scenes cross different capture setups unexplored.

\begin{figure}[!b]
    \centering
    \includegraphics[width=\linewidth]{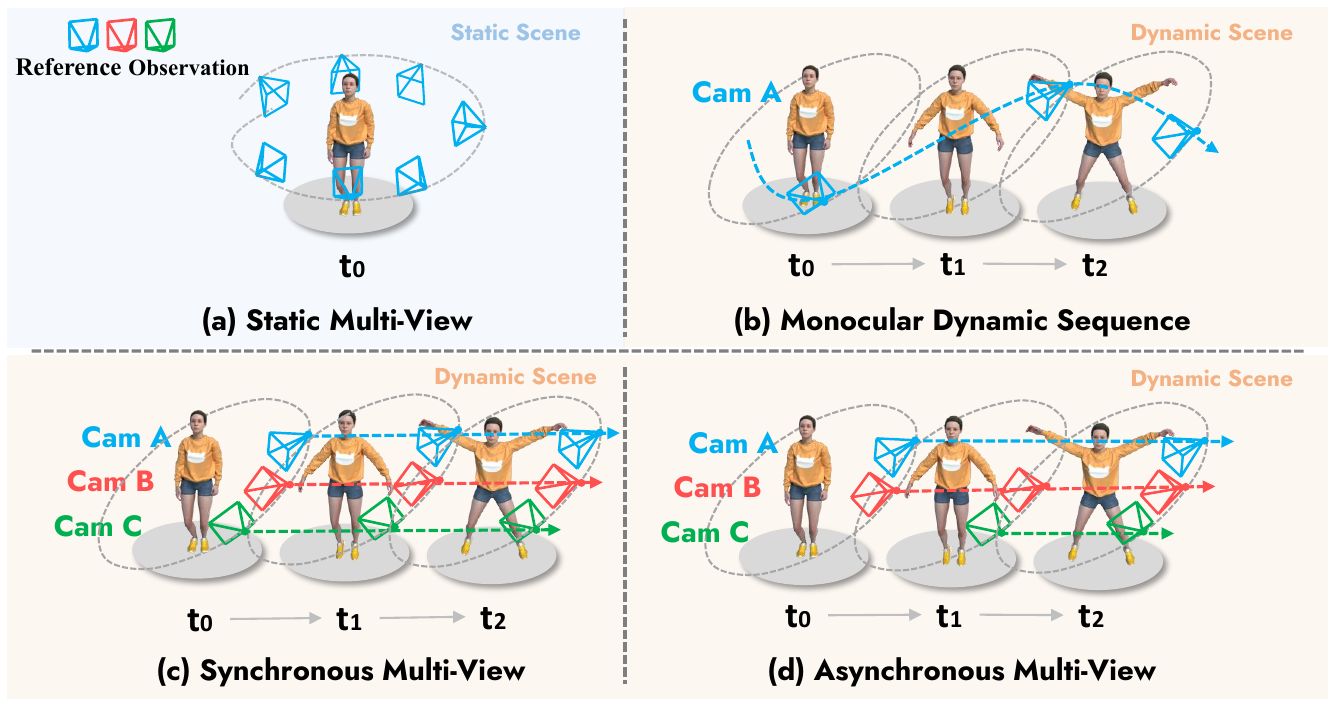}
    \caption{\textbf{Representative space-time sampling patterns of reference observations.}
    The four panels illustrate static multi-view observations,
    monocular dynamic sequences, synchronized multi-view
    observations, and asynchronous multi-view observations.
    Each reference image is associated with a timestamp and
    camera parameters, allowing all four settings to share
    the same reference-set representation.
    The illustrated patterns are representative rather than
    exhaustive.}
    \label{fig:unified}
\end{figure}

To bridge this gap, we ask whether a single latent-based feed-forward model can leverage its representational flexibility to unify static and dynamic view synthesis across arbitrary capture setups (Fig.~\ref{fig:teaser} and Fig.~\ref{fig:unified}). We formulate this task as \emph{Space-Time Novel View Synthesis}. Given a set of posed, timestamped reference images from a monocular video or a synchronous or asynchronous multi-camera sequence, the goal is to synthesize an image at a queried camera pose and timestamp. However, realizing this formulation poses two fundamental challenges. First, mixed-time inputs in the dynamic scene create a sharp tension between spatial complementarity and temporal discrepancy: views captured across different viewpoints and timestamps provide vital geometric cues for occluded regions~\citep{wang2021ibrnet,liu2022neuray,johari2022geonerf,li2023dynibar}, yet depict conflicting dynamic states~\citep{kim2024syncnerf,lee2026synctrack4d} that naive cross-view aggregation blends into severe ghosting~\citep{btimer,choi2025humancalibration,xu2026unsyncedgs}. Second, lacking explicit 3D geometric inductive biases, training a latent model from scratch to disentangle camera motion from scene dynamics~\citep{yoon2020coherentdepths,li2021nsff,xian2021spacetime,gao2022dycheck} demands massive multi-view 4D datasets that remain far scarcer than static 3D data~\citep{ling2024dl3dv,watson2025controlling,wu2025cat4d,huang2026spacetimepilot}. 

\begin{figure}[t]
    \centering
    \includegraphics[width=\linewidth]{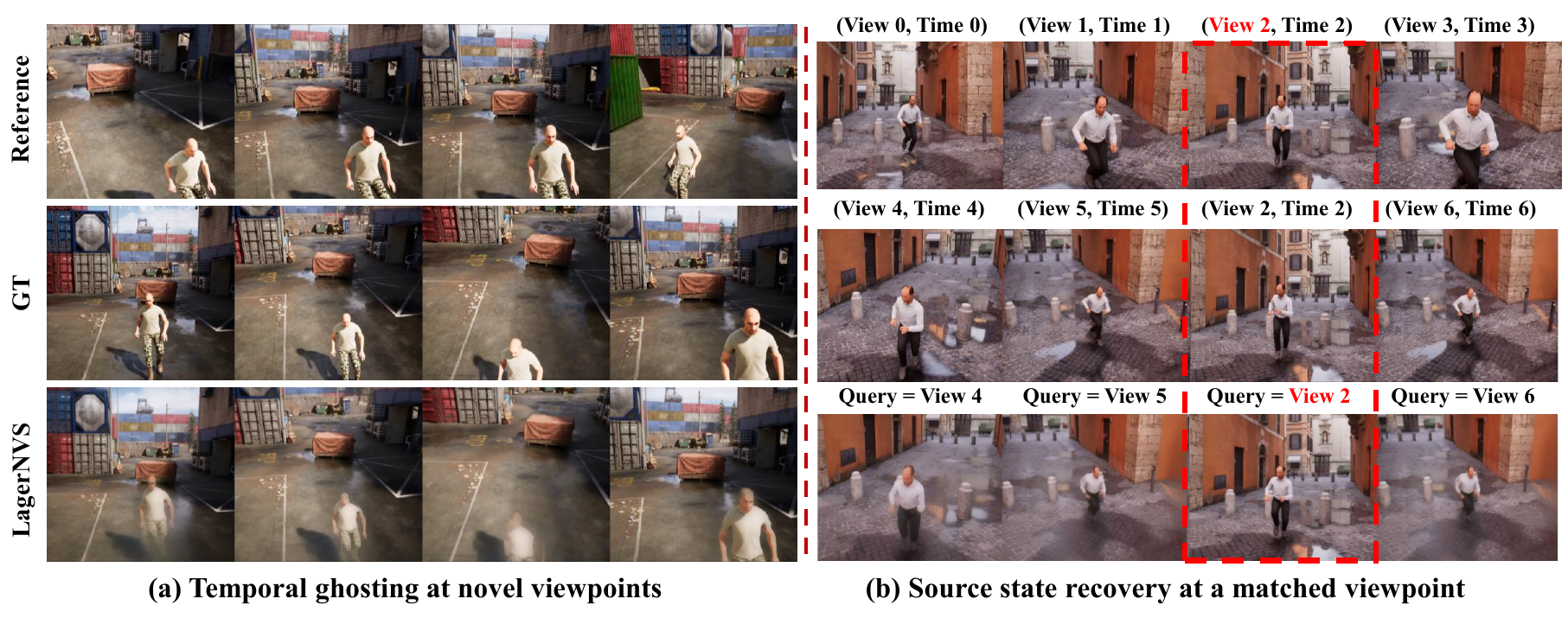}
    \caption{\textbf{Pretrained NVS method on temporally inconsistent observations.} (a) LagerNVS \citep{szymanowicz2026lagernvs} preserves sharp backgrounds but produces temporal ghosting on moving subjects at novel viewpoints. (b) When applied to mixed-time references, LagerNVS still exhibits ghosting at novel viewpoints (Views 4--6), whereas at a matched source viewpoint (View 2,highlighted by the red dashed box) it sharply recovers the corresponding source-time state observed at View 2.}
    \label{fig:frozen_static}
\end{figure}

In order to overcome these challenges, a paradigm is required that can resolve cross-time conflicts in the dynamic scenes, without learning 3D spatial rendering from scratch. We investigated how a pretrained static latent NVS model behaves when given mixed-time dynamic inputs (Fig.~\ref{fig:frozen_static}). Remarkably, the frozen model renders sharp static geometry at novel viewpoints, confines ghosting to moving subjects, and reconstructs each source view faithfully from its native camera. Controlled probes and spectral analyses (Appendices~\ref{app:nav:1}, \ref{app:nav:8}, and~\ref{app:nav:9}) further uncover three structural properties of this frozen latent space: (i) dynamic states captured at each source timestamp remain locally intact around their source cameras without representational collapse, (ii) cross-time token residuals occupy a low-dimensional directional subspace, and (iii) intermediate encoder layers already retain accessible correspondence and motion cues. Together, these findings reveal that space-time synthesis need not relearn 3D spatial rendering from scratch, and can instead be formulated as \emph{target-time residual adaptation} within a frozen static latent space.

Based on these observations, we propose \textbf{AnySpaceTime}, to our knowledge the first unified latent-based feed-forward framework for space-time novel view synthesis that generalizes seamlessly across static, monocular, synchronous, and asynchronous dynamic observations with pure RGB supervision. Specifically, we cast arbitrary camera capture configurations into a \emph{Unified Reference Set} of posed, timestamped views, allowing a single model to handle heterogeneous camera rigs. To preserve strong 3D geometric priors without disentangling camera and scene motion from scratch, we keep both the pretrained spatial encoder and viewpoint-conditioned decoder frozen as backbone, feeding intermediate encoder features into a lightweight motion branch. Inspired by low-rank motion factorizations in 3D~\citep{kratimenos2024dynmf,shapeofmotion} and exploiting the low-rank structure of cross-time latent residuals, this branch predicts scene-shared latent motion bases alongside source-anchored token coefficients conditioned on the target timestamp, assembling a compact temporal residual that shifts reference tokens smoothly to the query time while suppressing drift in static regions. We then adapt the frozen decoder via LoRA~\citep{hu2022lora} to render the modulated tokens without forgetting static priors. Crucially, because temporal adaptation operates on reference tokens prior to view decoding, spatial tokens and motion bases are computed once per scene and amortized across arbitrary query viewpoints. Trained end-to-end purely with RGB supervision, requiring neither 3D/flow annotations nor test-time optimization, a single unified model spans all capture patterns in Fig.~\ref{fig:unified}, outperforming setup-specific dynamic baselines across monocular and multi-view benchmarks while preserving static NVS fidelity.

In summary, this work makes the following contributions:
\begin{itemize}[leftmargin=2.em, itemsep=2pt, topsep=2pt, parsep=0pt]

    \item We propose \emph{AnySpaceTime}, to our knowledge the first unified latent-based feed-forward framework that handles static and dynamic observations within a single model, trained end-to-end with pure RGB supervision.
    \item We study \emph{Space-Time NVS} that formulates static and dynamic rendering across heterogeneous camera layouts under a \emph{Unified Reference Set}, enabling joint training and standardized evaluation across static multi-view, monocular dynamic, and synchronous or asynchronous multi-view setups within a single model.
    \item We introduce a \emph{factorized temporal representation} for
    modeling dynamic object motion, combining scene-dependent shared motion
    bases with source-local, token-wise coefficients conditioned on the target
    time. This design enables a single model to handle diverse static and
    dynamic observation patterns without setting-specific fine-tuning.
    
\end{itemize}

\section{Related Work}

\noindent \textbf{Feed-forward novel view synthesis.} Feed-forward NVS synthesizes novel views of unseen scenes without per-scene optimization, using either explicit 3D representations~\citep{pixelsplat,mvsplat} or learned renderable features~\citep{jin2025lvsm,rayzer,szymanowicz2026lagernvs}, but typically assumes static scenes. Recent works extend this paradigm to dynamic scenes via time-varying Gaussians~\citep{nutworld,lin2026movies,dgslrm,btimer} or image-space refinement~\citep{kim2026c4g}, often tailored to specific capture setups. In contrast, \textbf{AnySpaceTime} unifies static and dynamic NVS across diverse capture regimes by adapting pretrained renderable latent features to the target timestamp under pure RGB supervision.

\noindent \textbf{Dynamic and feed-forward 4D representations.}
Dynamic scene representations often model temporal variation via canonical deformation or shared motion bases~\citep{pumarola2020d,4dgs,kratimenos2024dynmf,shapeofmotion}, but require per-scene optimization. Recent feed-forward 4D methods instead predict geometry and motion directly, including queried 3D points or relative motion~\citep{d4rt,4rc}, dense trajectories~\citep{omnix}, and structured motion bases~\citep{sm4rt}. Their primary outputs are geometric quantities rather than directly renderable appearance representations. In contrast, \textbf{AnySpaceTime} learns shared latent motion bases that directly adapt renderable features without explicit 4D geometry or trajectory prediction.

{\noindent \textbf{Diffusion-based space-time synthesis.} Recent diffusion models condition view synthesis on both camera pose and time, including cascaded space-time diffusion in 4DiM~\citep{watson2025controlling} and multi-view video diffusion in CAT4D~\citep{wu2025cat4d}, which further reconstructs 4D Gaussians via per-scene optimization. Unlike iterative diffusion sampling, \textbf{AnySpaceTime} synthesizes target views in a single feed-forward pass by adapting pretrained spatial representations without test-time optimization.}


\section{Method}

\begin{figure}[!t]
    \centering
    \includegraphics[width=\linewidth]{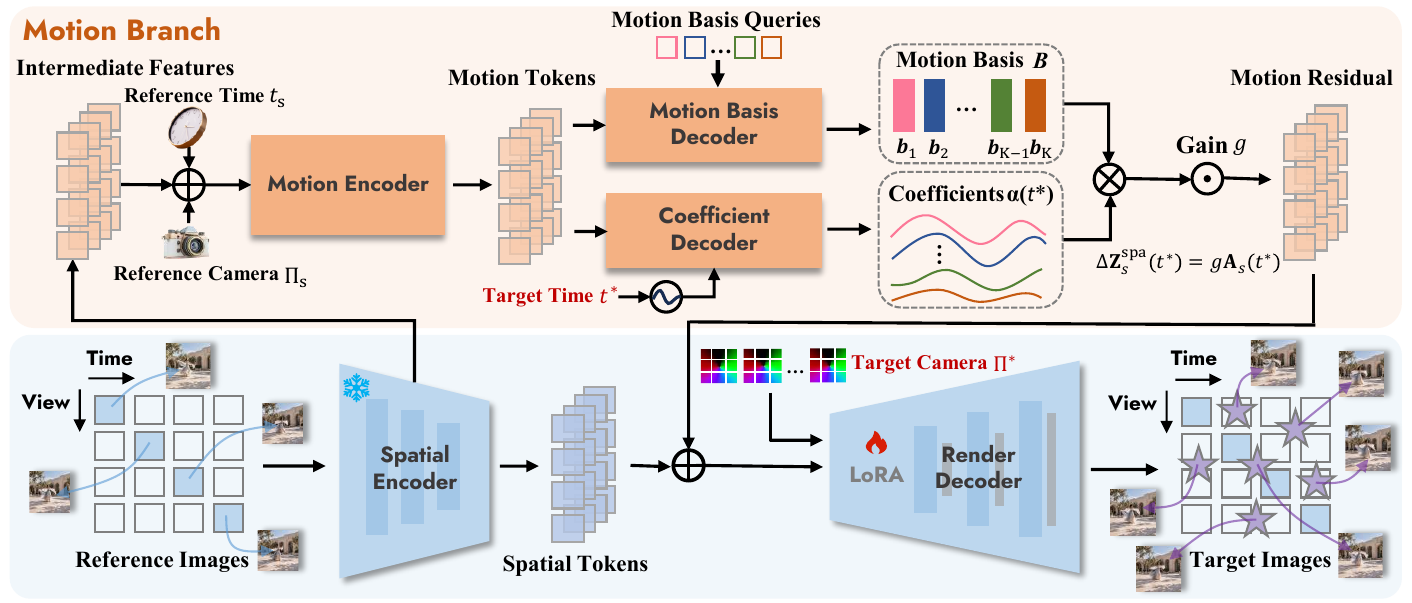}
    \caption{\textbf{AnySpaceTime model architecture.} A frozen spatial encoder extracts spatial tokens and intermediate features from the reference images and cameras. The motion encoder combines the intermediate features with reference-ray and time embeddings to produce motion tokens. Learnable queries extract shared motion bases $\mathbf{B}$, while a target-time-conditioned coefficient decoder predicts reference-anchored coefficients $\mathbf{A}_s(t^\ast)$. Their product forms a motion residual $g\mathbf{A}_s(t^\ast)\mathbf{B}$, which updates the spatial tokens. Conditioned on the target camera $\Pi^\ast$, the LoRA-adapted render decoder synthesizes the target image.}
    \label{fig:overview}
\end{figure}

We propose \textbf{AnySpaceTime}, a feed-forward framework for synthesizing a target image from posed, timestamped references at a specified time and viewpoint. As shown in Fig.~\ref{fig:overview}, a frozen pretrained NVS encoder extracts spatial tokens and intermediate features from the reference set. A lightweight motion branch aggregates the intermediate features and factorizes temporal variation into scene-shared motion bases and reference-anchored coefficients conditioned on the target time. Their weighted combination produces a motion residual that adapts the spatial tokens to the target-time scene state. A LoRA-adapted render decoder~\citep{hu2022lora}, conditioned on the target camera then synthesizes the image from the adapted tokens.

\subsection{Problem Formulation}
\label{sec:space_time_reference_query}

We formulate static multi-view, dynamic monocular, and synchronous or asynchronous multi-view NVS under a common observation interface, the \textbf{Unified Reference Set} $\mathcal{R}$ (Fig.~\ref{fig:unified}):
\begin{equation}
\mathcal{R}
=
\left\{(\mathbf{I}_s,t_s,\Pi_s)\right\}_{s=1}^{S},
\label{eq:ast_reference}
\end{equation}
where $\mathbf{I}_s$ 
$t_s$, and $\Pi_s$ denote the RGB image, timestamp, and
camera parameters of observation $s$ respectively.
Given $\mathcal{R}$ and a target query specifying time $t^*$ and camera parameters $\Pi^*$,
our model $\mathcal{M}_\theta$ with trainable parameters $\theta$ predicts
\begin{equation}
\hat{I}^* = \mathcal{M}_\theta(\mathcal{R}, t^*, \Pi^*),
\end{equation}
where $I^*$ denotes the corresponding ground-truth target image.
For dynamic scenes with a nonzero reference time span, we map the reference timestamps to $[0,1]$ using their $\min$/$\max$ values and specify $t^\ast\in[0,1]$ on the same scale; otherwise, we set $t_s=t^\ast=0$.

\subsection{Spatial and Motion Encoding}
\label{sec:spatial_prior_encoding}

\noindent \textbf{Spatial Encoder.} To obtain spatial priors, we encode the reference observations with a frozen spatial encoder $\text{Encoder}_{\text{spa}}$ pretrained on diverse static-scene NVS datasets~\citep{szymanowicz2026lagernvs}. Given the posed
reference images, it extracts spatial tokens and intermediate features. Formally,
\begin{equation}
(\mathbf{z}_{\mathrm{spa}},\mathbf{z}_{\mathrm{int}})
=
\text{Encoder}_{\text{spa}}(\mathbf{I},\Pi).
\label{eq:ast_spatial_encoding}
\end{equation}

\noindent \textbf{Motion Encoder.} We extract intermediate features from layers [12, 16, 24] of the frozen spatial encoder, selected empirically (Appendix~B). The multi-layer features are concatenated along the channel dimension, fused by an MLP into
$\mathbf z_{\rm int}$, then augmented with reference-ray and timestamp embeddings before being processed by a trainable Transformer-based motion encoder with alternating attention:
\begin{equation}
\mathbf{z}_{\mathrm{mot}}
=
\text{Encoder}_{\text{mot}}\!\left(
    \mathbf{z}_{\mathrm{int}}
    +\Phi_{\mathrm{ray}}(\Pi)
    +\Phi_{\mathrm{time}}(t)
\right).
\label{eq:ast_motion_encoding}
\end{equation}
Here $\Phi_{\mathrm{ray}}$ embeds the reference ray at each
token location (see Appendix~\ref{app:nav:11}), while $\Phi_{\mathrm{time}}$ embeds the
timestamp and broadcasts it across tokens from the same
reference image. The motion encoder alternates attention
within and across reference images to produce motion tokens
$\mathbf{z}_{\mathrm{mot}}$.

\begin{figure}[!t]
    \centering
    \includegraphics[width=1\linewidth]{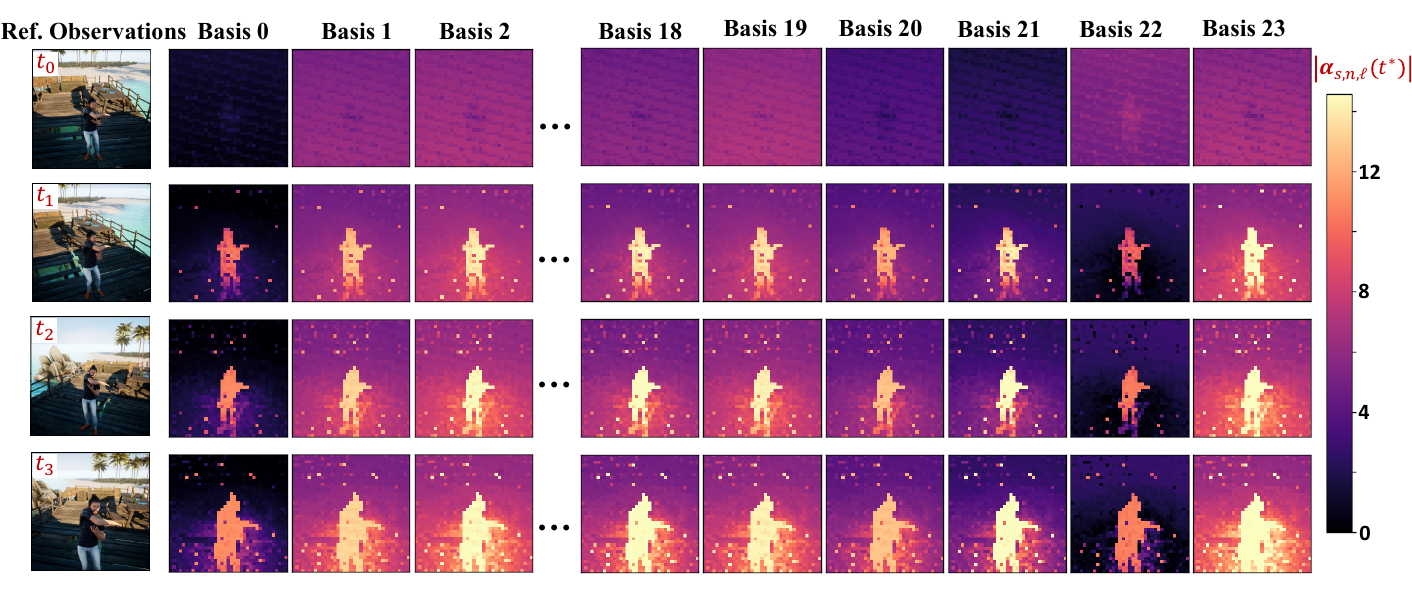}
    \caption{\textbf{Motion coefficient maps across reference observations.}
    The left column shows reference images at $t_0$--$t_3$; the remaining columns show coefficient magnitudes $|\alpha_{s,m}(t^\ast)|$ for selected motion bases at $t^\ast=t_0$. Responses are weak for the time-aligned reference at $t_0$ and strongest around the moving person in the other references, with varying strengths across bases.}
    \label{fig:coefficient}
\end{figure}

\subsection{Factorized Temporal Adaptation and Rendering}
\label{sec:factorization}

Dynamic NVS is highly under-constrained, and motion changes across spatial
locations are often correlated. Existing trajectory-based and factorized 4D
representations therefore model temporal variation using shared bases and
local coefficients
\citep{akhter2008nonrigid,fridovichkeil2023kplanes,cao2023hexplane,
shao2023tensor4d,kratimenos2024dynmf}. Following this principle, we model
temporal variation as a low-rank residual in the latent spatial-token space
rather than explicitly deforming 3D geometry.

In our setting, the pretrained static NVS backbone already encodes source-view
geometry and appearance. We therefore preserve the source spatial tokens and
adapt them through a residual, allowing the temporal branch to capture
source-to-target changes while maintaining spatial alignment. The residual is
factorized into shared motion bases, which describe scene-conditioned
directions of feature change, and reference- and time-dependent coefficients,
which determine their contribution to each token at the target time $t^*$.

\noindent \textbf{Motion Basis Decoder.} The motion basis decoder learns a reference-dependent basis from the extracted motion tokens. We train a set of learnable queries
$\mathbf{q}_{\mathrm{basis}}\in\mathbb{R}^{K\times d}$
to aggregate motion tokens through cross-attention:
\begin{equation}
\mathbf{B}
=
\operatorname{RowNorm}\!\left(
    \text{Decoder}_{\text{basis}}\!\left(
        \mathbf{q}_{\mathrm{basis}},
        \operatorname{Concat}(\mathbf{z}_{\mathrm{mot}})
    \right)
\right),
\label{eq:ast_basis}
\end{equation}
where $\mathbf{B}=[b_1, b_2, \cdots, b_K]\in\mathbb{R}^{K\times d}$ is specific to
the unified reference set and independent of $t^\ast$.


\noindent \textbf{Coefficient Decoder.}
For each reference $s$, we form target-time-conditioned
queries from its spatial and motion tokens:
\begin{equation}
\mathbf{q}_{\mathrm{coeff},s}(t^\ast)
=
\operatorname{LayerNorm}\!\left(
    \mathbf{z}_{\mathrm{spa},s}
    +\mathbf{z}_{\mathrm{mot},s}
    +\Phi_{\mathrm{coeff}}\!\left(
        \mathbf{r}_s,\mathbf{p}_s,t^\ast,t^\ast-t_s
    \right)
\right).
\label{eq:ast_conditioned_token}
\end{equation}
Here $\mathbf{r}_s$ and $\mathbf{p}_s$ are the reference
ray and patch position at each token location.
$\Phi_{\mathrm{coeff}}$ combines them with the target time
$t^\ast$ and relative time $t^\ast-t_s$, which are shared
across tokens of reference $s$, to produce an $N\times d$
embedding. Thus,
$\mathbf{q}_{\mathrm{coeff},s}(t^\ast)\in\mathbb{R}^{N\times d}$,
where $N$ is the number of tokens per reference.
Using these queries and the motion tokens of reference $s$
as keys and values, the coefficient decoder predicts
\begin{equation}
\mathbf{A}_s(t^\ast)
=
\text{Decoder}_{\text{coeff}}\!\left(
    \mathbf{q}_{\mathrm{coeff},s}(t^\ast),
    \mathbf{z}_{\mathrm{mot},s}
\right)
\in\mathbb{R}^{N\times K},
\label{eq:ast_coefficients}
\end{equation}
with $K$ coefficients for each reference token.

\noindent \textbf{Motion Residual.}
The basis and coefficients combine into a motion residual,
which updates the source spatial tokens:
\begin{align}
\Delta\mathbf{z}_{\mathrm{spa},s}(t^\ast)
&=g\,\mathbf{A}_s(t^\ast)\mathbf{B},
\label{eq:ast_factorization}\\
\widetilde{\mathbf{z}}_{\mathrm{spa},s}(t^\ast)
&=\mathbf{z}_{\mathrm{spa},s}
  +\Delta\mathbf{z}_{\mathrm{spa},s}(t^\ast),
\label{eq:ast_temporal_update}
\end{align}
where $g$ is a learnable scalar gain. At a fixed target time,
the adapted tokens can be reused across target viewpoints;
the target camera enters the subsequent render decoder.

Fig.~\ref{fig:coefficient} visualizes the coefficient
magnitudes $|\alpha_{s,n,k}(t^\ast)|$ at their corresponding
reference-image locations. The responses concentrate on
the moving subject and remain weak over largely static regions,
indicating that temporal adaptation is spatially localized.
Moreover, the time-aligned reference exhibits substantially
weaker responses, suggesting that smaller updates are required
when the source state already matches the target time.
The basis-dependent response patterns further show that local
temporal changes are expressed through different combinations
of the shared motion bases.

\noindent \textbf{Render Decoder.}
We initialize the render decoder from pretrained
LagerNVS~\citep{szymanowicz2026lagernvs}, freeze its
original weights, and fine-tune it with
LoRA~\citep{hu2022lora}. For a fixed reference set, the
spatial tokens, motion tokens, and motion basis matrix are
computed once. Each target time $t^\ast$ determines new
coefficients and hence updated spatial tokens. Conditioned
on the target camera $\Pi^\ast$, the render decoder directly
synthesizes the target image from these updated tokens.

\begin{figure}[!t]
    \centering
    \includegraphics[width=\linewidth]{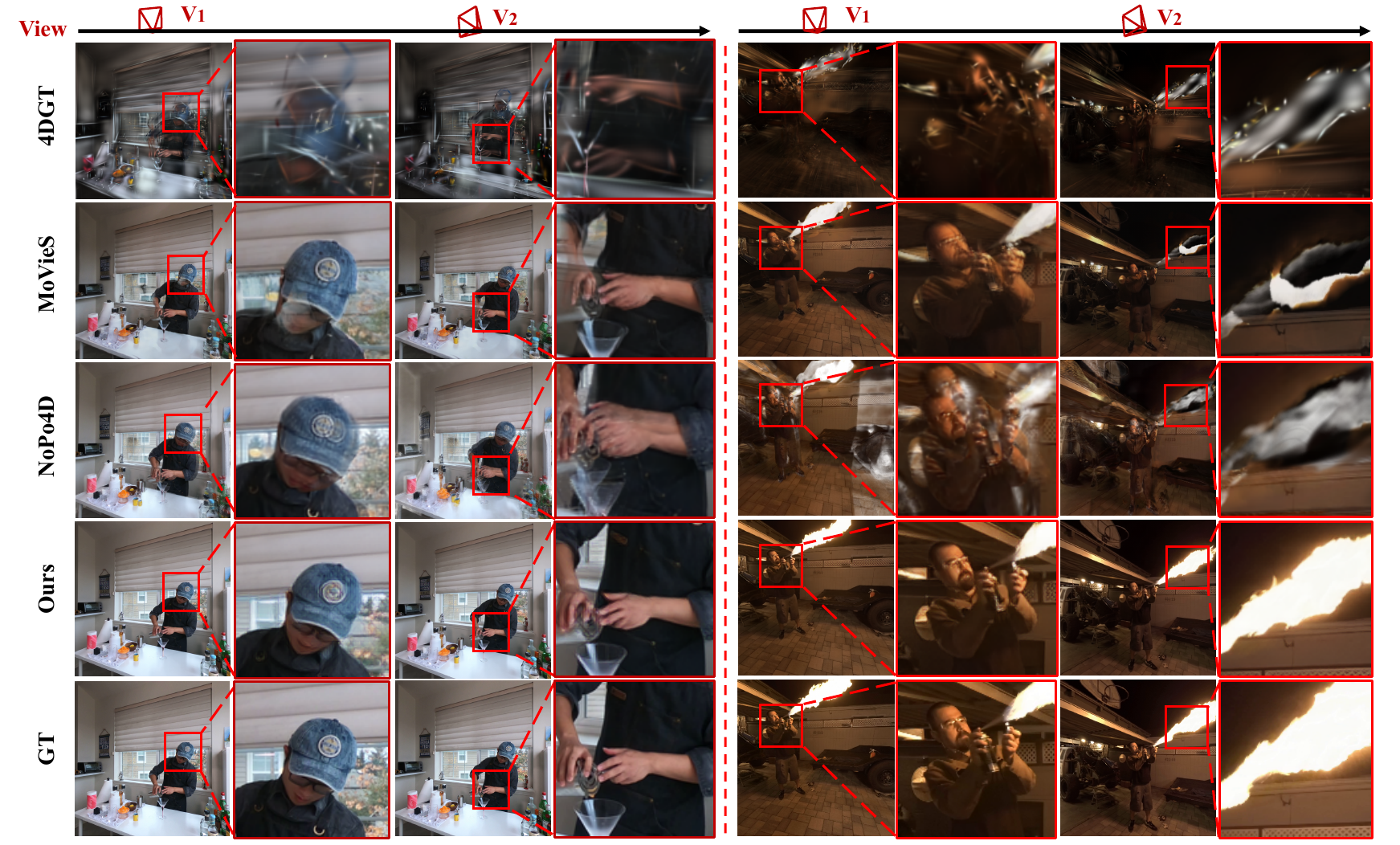}
    \caption{\textbf{Qualitative comparison of spatial queries at a fixed target time.}
    Given the same reference observations and target time, we synthesize different target viewpoints ($\mathrm{V}_1$ and $\mathrm{V}_2$). Red boxes highlight enlarged regions for detailed comparison.}
    \label{fig:fixed-time}
\end{figure}

\subsection{Losses}
\label{sec:training}



\noindent \textbf{Reconstruction Loss.}
We optimize the motion branch and the renderer's LoRA parameters, while keeping the
spatial encoder and the original renderer parameters frozen. Given a unified reference set
$\mathcal{R}$, we sample eight target timestamps with eight target views at each timestamp,
yielding $J=64$ target observations. For each target, AnySpaceTime predicts
$\hat{I}_j = \mathcal{M}_\theta(\mathcal{R}, t_j^*, \Pi_j^*)$,
with $I_j^*$ denoting the corresponding ground-truth target image.
To optimize AnySpaceTime, we use a combined loss function consisting of the MSE Loss and 
LPIPS loss ~\citep{zhang2018perceptual} as
\begin{equation}
\mathcal{L}_{\mathrm{recon}}
=
\frac{1}{J}\sum_{j=1}^{J}
\left[
\lambda_{\mathrm{MSE}}
\mathcal{L}_{\mathrm{MSE}}(\hat{I}_j, I_j^*)
+
\lambda_{\mathrm{LPIPS}}
\mathcal{L}_{\mathrm{LPIPS}}(\hat{I}_j, I_j^*)
\right].
\end{equation}
where $\lambda(\cdot)$ are the coefficients.

\noindent \textbf{Orthogonality Loss.}
To discourage redundant motion-basis directions, we regularize
the row-normalized basis matrix
$\mathbf{B}\in\mathbb{R}^{K\times d}$
defined in Sec.~\ref{sec:factorization}, where
$K$ is the number of motion bases and $d$ is their feature dimension:
\begin{equation}
\mathcal{L}_{\mathrm{ortho}}(\mathbf{B})
=
\frac{2}{K(K-1)}
\sum_{k=1}^{K-1}
\sum_{k'=k+1}^{K}
\left(\mathbf{b}_k^\top\mathbf{b}_{k'}\right)^2,
\qquad K>1.
\label{eq:ast_basis_orthogonality}
\end{equation}
This loss penalizes correlations between distinct motion bases,
encouraging them to capture complementary directions of temporal variation.

\noindent \textbf{Total Loss.}
The overall training objective combines the reconstruction loss
with the motion-basis regularization:
\begin{equation}
\mathcal{L}_{\mathrm{total}}
=
\mathcal{L}_{\mathrm{recon}}
+
\lambda_{\mathrm{ortho}}
\mathcal{L}_{\mathrm{ortho}}(\mathbf{B}),
\label{eq:ast_training_objective}
\end{equation}
where $\lambda_{\mathrm{ortho}}$ controls the strength of the
orthogonality regularization.

\begin{figure}[!t]
    \centering
    \includegraphics[width=\linewidth]{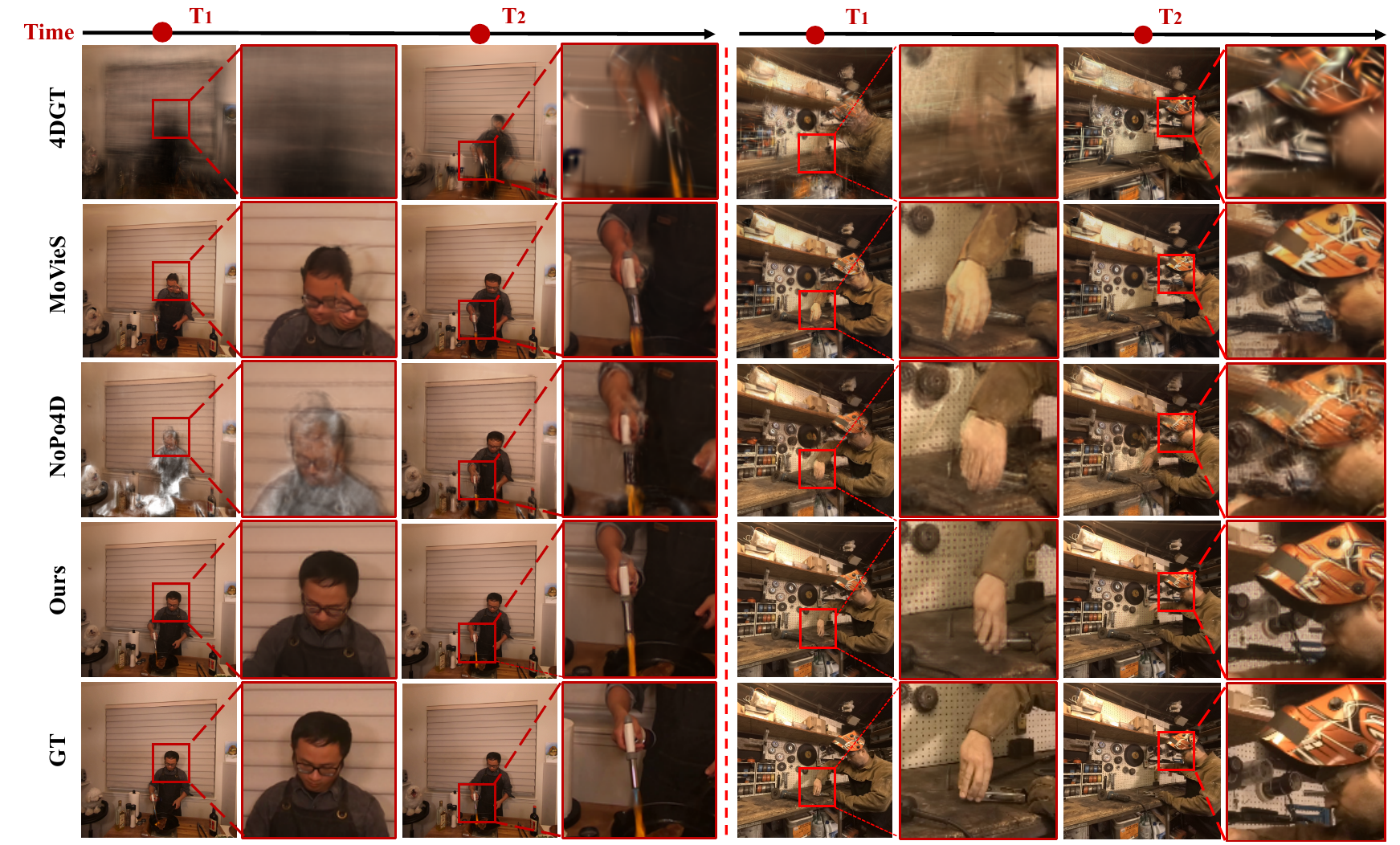}
    \caption{\textbf{Qualitative comparison of temporal queries at a fixed target viewpoint.}
    Given the same reference observations and target viewpoint, we synthesize different target times ($\mathrm{T}_1$ and $\mathrm{T}_2$). Red boxes highlight enlarged regions for detailed comparison.}
    \label{fig:fixed-view}
\end{figure}

\section{Experiments}
\label{sec:experiments}

AnySpaceTime is trained under the Unified Reference Set of different
observation patterns defined in Sec.~\ref{sec:space_time_reference_query}.
We evaluate a single model across three representative settings:
monocular-video observations (Fig.~\ref{fig:unified}(b)),
synchronous and asynchronous multi-view observations
(Fig.~\ref{fig:unified}(c) and (d)), and static multi-view observations
(Fig.~\ref{fig:unified}(a)).
We further conduct ablation studies to assess the contribution of each
component of AnySpaceTime.

\subsection{Experimental Setup}
\label{sec:exp_setup}

\noindent \textbf{Training datasets.}
Following the Unified Reference Set introduced in Sec.~\ref{sec:space_time_reference_query}, we train our method on ARKitScenes~\citep{baruch2021arkitscenes}, SynCamVideo~\citep{bai2025syncammaster}, Ego-Exo4D~\citep{grauman2024egoexo4d}, and the table- and room-scale subsets of ACE-Data-0~\citep{cao2026acedata0}.

\noindent \textbf{Evaluation protocol.} 
A single jointly trained model is applied to all settings without setting-specific fine-tuning or test-time optimization, allowing us to evaluate its ability to handle diverse spatial and temporal sampling patterns within a unified framework.
On all quantitative tasks we use standard metrics:
Peak Signal-to-Noise Ratio (PSNR), Structural Image Similarity (SSIM~\citep{wang2004ssim}), and Perceptual Similarity (LPIPS~\citep{zhang2018perceptual}).

\noindent \textbf{Implementation details.}
We initialize AnySpaceTime from LagerNVS~\citep{szymanowicz2026lagernvs} and freeze the spatial encoder. The motion branch and rank-8 renderer LoRA~\citep{hu2022lora} are trained for 16,000 iterations at $512\times512$ resolution with eight reference images per example and 24 motion bases. Temporal adaptation uses target RGB supervision and basis orthogonality regularization. More details are provided in Appendix~\ref{app:details}.


\subsection{Monocular Dynamic Novel View Synthesis}
\label{sec:Novel View Synthesis}
For the monocular dynamic sequence setting in Fig.~\ref{fig:unified}(b), we use eight frames from a monocular video of a dynamic scene as reference observations. We then evaluate target queries at both observed reference times and unobserved intermediate times within the reference interval, with detailed protocols provided in Appendix~\ref{app:evaluation_protocol}. Table~\ref{tab:monocular_dynamic} reports quantitative results on
Neural 3D Video~\citep{li2022neural3dvideo},
Immersive~\citep{broxton2020immersive}, and
PKU-DyMVHumans~\citep{zheng2024PKU-DyMVHumans}.
AnySpaceTime achieves the best performance across all metrics and datasets,
with PSNR improvements of 3.92, 6.34, and 2.38 dB over the strongest
baseline, respectively.
Qualitative comparisons are shown in
Figs.~\ref{fig:fixed-time} and~\ref{fig:fixed-view}, which evaluate
viewpoint variation at a fixed target time and temporal variation at a fixed
target viewpoint, respectively.

\begin{table}[!t]
  \centering
  \caption{\textbf{Quantitative comparison for Space-Time NVS with monocular-video observations.}
  Results on three dynamic-scene benchmarks, Neural 3D Video~\citep{li2022neural3dvideo}, Immersive~\citep{broxton2020immersive}, and PKU-DyMVHumans~\citep{zheng2024PKU-DyMVHumans}, using the monocular-video observation pattern illustrated in Fig.~\ref{fig:unified}(b).
  \textsuperscript{\ding{72}} denotes C4G without VDM, and \textsuperscript{\ding{73}} denotes NeoVerse without refinement.
The best and second-best results are highlighted in bold and underlined, respectively.}
  \label{tab:monocular_dynamic}
  \footnotesize
  \setlength{\tabcolsep}{2pt}
  \begin{tabular*}{\textwidth}{@{\extracolsep{\fill}}l ccc ccc ccc@{}}
    \toprule
    & \multicolumn{3}{c}{Neural 3D Video}
    & \multicolumn{3}{c}{Immersive}
    & \multicolumn{3}{c}{PKU-DyMVHumans} \\
    \cmidrule(lr){2-4}\cmidrule(lr){5-7}\cmidrule(lr){8-10}
    Method & PSNR$\uparrow$ & SSIM$\uparrow$ & LPIPS$\downarrow$
    & PSNR$\uparrow$ & SSIM$\uparrow$ & LPIPS$\downarrow$
    & PSNR$\uparrow$ & SSIM$\uparrow$ & LPIPS$\downarrow$ \\
    \midrule
    4DGT~\citep{xu2025fourDGT}
      & 12.30 & 0.415 & 0.549
      & 11.21 & 0.348 & 0.623
      & 17.32 & \underline{0.715} & 0.373 \\
    C4G\textsuperscript{\ding{72}}~\citep{kim2026c4g}
      & 14.55 & 0.465 & 0.554
      & \underline{14.09} & \underline{0.505} & 0.772
      & 16.72 & 0.531 & 0.406 \\
    MoVieS~\citep{lin2026movies}
      & \underline{18.12} & \underline{0.652} & \underline{0.211}
      & 13.46 & 0.435 & \underline{0.439}
      & \underline{20.55} & 0.571 & \underline{0.210} \\
    NeoVerse\textsuperscript{\ding{73}}~\citep{yang2026neoverse}
      & 12.40 & 0.360 & 0.522
      & 10.49 & 0.233 & 0.771
      & 16.17 & 0.616 & 0.461 \\
    NoPo4D~\citep{balice2026nopo4d}
      & 13.20 & 0.508 & 0.339
      & 7.51 & 0.400 & 0.658
      & 10.41 & 0.448 & 0.528 \\
    \midrule

    AnySpaceTime (Monocular-only)
    & 21.33 & 0.682 & 0.179
    & 19.85 & 0.597 & 0.339
    & 22.18 & 0.821 & 0.161 \\

    \textbf{AnySpaceTime}
      & \textbf{22.04} & \textbf{0.707} & \textbf{0.155}
      & \textbf{20.43} & \textbf{0.622} & \textbf{0.311}
      & \textbf{22.93} & \textbf{0.842} & \textbf{0.139} \\
    \bottomrule
  \end{tabular*}
\end{table}

\begin{table}[!t]
    \centering
    \caption{\textbf{Quantitative comparison for Space-Time NVS with synchronous and asynchronous multi-view observations.}
    Results on Neural 3D Video~\citep{li2022neural3dvideo} using the synchronous and asynchronous multi-view observation patterns illustrated in Fig.~\ref{fig:unified}(c) and (d), respectively.
    The best and second-best results are highlighted in bold and underlined, respectively.}
    \label{tab:multiview_dynamic}

    \footnotesize

    \begin{tabular*}{\linewidth}{@{\extracolsep{\fill}}l ccc ccc@{}}
        \toprule
        & \multicolumn{3}{c}{Synchronous Multi-view}
        & \multicolumn{3}{c}{Asynchronous Multi-view} \\
        \cmidrule(lr){2-4}\cmidrule(lr){5-7}
        Method & PSNR$\uparrow$ & SSIM$\uparrow$ & LPIPS$\downarrow$
        & PSNR$\uparrow$ & SSIM$\uparrow$ & LPIPS$\downarrow$ \\
        \midrule
        4DGT~\citep{xu2025fourDGT}
          & 18.15 & 0.579 & 0.393
          & 18.11 & 0.586 & 0.383 \\
        MoVieS~\citep{lin2026movies}
          & \underline{21.81} & \textbf{0.740} & \underline{0.151}
          & \underline{21.74} & \textbf{0.742} & \underline{0.153} \\
        NoPo4D~\citep{balice2026nopo4d}
          & 17.39 & 0.540 & 0.240
          & 17.10 & 0.541 & 0.241 \\
        \midrule
        AnySpaceTime (Monocular-only)
            & 22.25 & 0.701 & 0.138 & 22.11 & 0.700 & 0.140 \\
        
        \textbf{AnySpaceTime}
          & \textbf{22.87} & \underline{0.713} & \textbf{0.117}
          & \textbf{22.94} & \underline{0.714} & \textbf{0.116} \\
        \bottomrule
    \end{tabular*}
\end{table}
\subsection{Multi-View Spacetime Novel View Synthesis}

We further evaluate AnySpaceTime on Neural 3D Video~\citep{li2022neural3dvideo}
under the synchronous and asynchronous multi-view settings illustrated in
Fig.~\ref{fig:unified}(c) and (d).
The synchronous references share timestamps across cameras, while the asynchronous references are temporally misaligned; both settings use the same 64 target queries. As shown in Table~\ref{tab:multiview_dynamic}, AnySpaceTime outperforms the strongest baseline by 1.06 and 1.20 dB in PSNR, respectively, while maintaining nearly unchanged performance across the two settings.

\subsection{Static Novel-View Synthesis}

We further evaluate AnySpaceTime on static multi-view NVS using the
observation pattern in Fig.~\ref{fig:unified}(a), examining whether the
added temporal modeling preserves the spatial capability inherited from
LagerNVS~\citep{szymanowicz2026lagernvs}.
As shown in Table~\ref{tab:static_nvs}, AnySpaceTime remains close to
its backbone across three datasets.
It also consistently outperforms three specialized feed-forward 3DGS
baselines (pixelSplat~\citep{pixelsplat}, DepthSplat~\citep{xu2024depthsplat}, and AnySplat~\citep{jiang2025anysplat}) across all datasets.
Notably, the full temporal branch remains active during evaluation,
indicating that temporal modeling can be introduced without substantially
compromising the pretrained static NVS capability.

\subsection{Ablation Studies and Analysis}
\label{sec:ablations}

Tables~\ref{tab:component-ablation} and~\ref{tab:rank-ablation} summarize component and capacity ablations on Neural 3D Video (Neural3DV), Immersive, and PKU-DyMVHumans (PKU), using the same equal-weight average over seen and unseen target times as Table~\ref{tab:monocular_dynamic}. Full PSNR, SSIM, and LPIPS results for each temporal group are provided in Appendix~\ref{app:nav:13}.

\begin{table}[!t]
  \centering
  \caption{\textbf{Quantitative comparison for Space-Time NVS with static multi-view observations.}
  Results on the static-scene benchmarks RealEstate10K~\citep{zhou2018stereomagnification},
    DL3DV~\citep{ling2024dl3dv}, and ACID~\citep{liu2021infinitenature}, using the static multi-view observation pattern illustrated in Fig.~\ref{fig:unified}(a).
    LVSM~\citep{jin2025lvsm} and LagerNVS~\citep{szymanowicz2026lagernvs} are trained specifically for static-scene NVS and do not model temporal scene dynamics.
    The best and second-best results are highlighted in bold and underlined, respectively.
    }
  \label{tab:static_nvs}
  \footnotesize
  \setlength{\tabcolsep}{3.2pt}

  \resizebox{\textwidth}{!}{%
  \begin{tabular}{l ccc ccc ccc}
    \toprule
    & \multicolumn{3}{c}{RealEstate10K}
    & \multicolumn{3}{c}{DL3DV}
    & \multicolumn{3}{c}{ACID} \\
    \cmidrule(lr){2-4}
    \cmidrule(lr){5-7}
    \cmidrule(lr){8-10}

    Method
    & PSNR$\uparrow$ & SSIM$\uparrow$ & LPIPS$\downarrow$
    & PSNR$\uparrow$ & SSIM$\uparrow$ & LPIPS$\downarrow$
    & PSNR$\uparrow$ & SSIM$\uparrow$ & LPIPS$\downarrow$ \\
    \midrule

    pixelSplat~\citep{pixelsplat}
    & 19.78 & 0.718 & 0.315
    & 11.02 & 0.357 & 0.777
    & 23.45 & 0.745 & 0.345 \\

    DepthSplat~\citep{xu2024depthsplat}
    & 22.18 & 0.780 & 0.279
    & 12.08 & 0.391 & 0.696
    & 24.72 & 0.775 & 0.307 \\

    AnySplat~\citep{jiang2025anysplat}
    & 21.95 & 0.740 & 0.152
    & 13.34 & 0.419 & 0.485
    & 24.43 & 0.727 & 0.184 \\

    LVSM~\citep{jin2025lvsm}
    & \textbf{30.81} & \textbf{0.910} & \textbf{0.062}
    & 15.86 & 0.496 & 0.473
    & \textbf{31.69} & \textbf{0.878} & \textbf{0.089} \\

    LagerNVS~\citep{szymanowicz2026lagernvs}
    & \underline{29.85} & \underline{0.899} & 0.075
    & \textbf{19.65} & \textbf{0.601} & \underline{0.321}
    & \underline{30.89} & \underline{0.860} & 0.122 \\

    \midrule

    4DGT~\citep{xu2025fourDGT}
    & 14.09 & 0.590 & 0.371
    & 15.47 & 0.568 & 0.388
    & 8.68 & 0.218 & 0.688 \\

    MoVieS~\citep{lin2026movies}
    & 24.19 & 0.833 & 0.126
    & 14.41 & 0.427 & 0.431
    & 24.27 & 0.774 & 0.180 \\

    NoPo4D~\citep{balice2026nopo4d}
    & 12.10 & 0.541 & 0.466
    & 9.85 & 0.517 & 0.598
    & 12.29 & 0.400 & 0.470 \\

    \midrule
    
    AnySpaceTime (Monocular-only)
    & 28.86 & 0.883 & 0.076
    & 18.51 & 0.562 & 0.334
    & 29.62 & 0.841 & 0.115 \\
    
    \textbf{AnySpaceTime}
    & 29.51 & 0.894 & \underline{0.068}
    & \underline{19.18} & \underline{0.581} & \textbf{0.313}
    & 30.59 & 0.856 & \underline{0.102} \\

    \bottomrule
  \end{tabular}%
  }
\end{table}
\begin{table}[!t]
  \centering
  \footnotesize
  \setlength{\tabcolsep}{2pt}
  
  \begin{minipage}[t]{0.48\textwidth}
    \centering
    \caption{\textbf{Component ablation.} PSNR$\uparrow$, equally averaged over seen/unseen times. Full results: Table~\ref{tab:app_component_ablation}.}
    \label{tab:component-ablation}
    \begin{tabular*}{\linewidth}{@{\extracolsep{\fill}}lccc@{}}
      \toprule
      Variant & Neural3DV & Immersive & PKU \\
      \midrule
      w/o Unified Ref. Set & 21.33 & 19.85 & 22.18 \\
      w/o Motion Basis     & 20.94 & 19.50 & 21.83 \\
      w/o Renderer LoRA    & 21.77 & 20.17 & 22.62 \\
      w/o $\mathcal{L}_{\mathrm{ortho}}$ & \underline{21.81} & \underline{20.23} & \underline{22.68} \\
      \midrule
      \textbf{Ours} & \textbf{22.04} & \textbf{20.43} & \textbf{22.93} \\
      \bottomrule
    \end{tabular*}
  \end{minipage}%
  \hfill 
  \begin{minipage}[t]{0.48\textwidth}
    \centering
    \caption{\textbf{Motion-basis capacity.} PSNR$\uparrow$, equally averaged over seen/unseen times. Full results: Table~\ref{tab:app_basis_capacity}.}
    \label{tab:rank-ablation}
    \begin{tabular*}{\linewidth}{@{\extracolsep{\fill}}lccc@{}}
      \toprule
      Setting & Neural3DV & Immersive & PKU \\
      \midrule
      $K=8$           & 21.74 & 20.11 & 22.55 \\
      $K=16$          & 21.85 & 20.27 & 22.73 \\
      $K=32$          & \underline{21.94} & \underline{20.36} & \underline{22.85} \\
      \midrule
      $K=24$ (\textbf{Ours}) & \textbf{22.04} & \textbf{20.43} & \textbf{22.93} \\
      \bottomrule
    \end{tabular*}
  \end{minipage}
\end{table}

\noindent \textbf{Unified Reference Set.}
The Unified Reference Set (Sec.~\ref{sec:space_time_reference_query}) provides a common representation for the four observation patterns shown in Fig.~\ref{fig:unified}. To evaluate its benefit during training, we train a variant using only the conventional monocular-video observation pattern. The resulting performance drop relative to the full model demonstrates that training with the Unified Reference Set improves model performance.

\noindent \textbf{Motion basis.}
We replace the factorized residual $g\mathbf{A}_s(t^\ast)\mathbf{B}$ with a direct token-wise residual predictor while retaining the same temporal conditioning and motion features (implementation details in Appendix~\ref{app:nav:13}). This variant consistently underperforms the full model, supporting the benefit of constraining temporal updates through a shared low-dimensional basis. To examine basis capacity, we vary $K$ in Table~\ref{tab:rank-ablation} with all other model and training settings fixed. PSNR peaks at $K=24$ on all three datasets, with $K=32$ ranking second; we therefore use $K=24$ by default.

\noindent \textbf{Renderer LoRA adaptation.}
Removing the renderer LoRA causes a performance drop, indicating that lightweight adaptation helps the pretrained renderer decode temporally updated features. The LoRA update enables it to accommodate these features while retaining its learned spatial prior.

\noindent \textbf{Motion-basis orthogonality loss.}
Removing the orthogonality loss leads to a performance drop, indicating that encouraging the learned motion bases to capture complementary directions improves the shared motion representation.

\section{Conclusion}
We presented \textbf{AnySpaceTime}, a unified feed-forward framework that synthesizes novel views at arbitrary query viewpoints and timestamps from static multi-view, monocular dynamic, and synchronous or asynchronous multi-view observations via a Unified Reference Set. By preserving a frozen spatial encoder and modeling dynamics through factorized latent temporal adaptation (combining scene-shared motion bases, target-time token coefficients, and LoRA-adapted decoding), a single jointly trained model achieves high-fidelity dynamic synthesis under pure RGB supervision while retaining its pretrained static rendering capability. These results demonstrate that temporal dynamics can be effectively modeled directly within a renderable latent space in a single feed-forward pass, without explicit 4D geometry reconstruction, motion supervision, or test-time optimization.

AnySpaceTime currently assumes known camera parameters and relies primarily on temporal interpolation within the observed interval. Its performance may degrade when input observations provide insufficient visual evidence due to heavy occlusion, rapid non-rigid motion, or large temporal extrapolation. Future work could relax the known-pose assumption, incorporate generative or uncertainty-aware priors for ambiguous regions, and extend the framework to longer-horizon scene dynamics.

\clearpage

\bibliographystyle{\colabbibstyle}
\bibliography{reference}

@inproceedings{pixelsplat,
  title = {{pixelSplat: 3D Gaussian Splats from Image Pairs for Scalable Generalizable 3D Reconstruction}},
  author = {David Charatan and Sizhe Li and Andrea Tagliasacchi and Vincent Sitzmann},
  booktitle = {Proceedings of the IEEE/CVF Conference on Computer Vision and Pattern Recognition},
  year = {2024},
  eprint = {2312.12337},
  archivePrefix = {arXiv},
  url = {https://arxiv.org/abs/2312.12337}
}

@inproceedings{mvsplat,
  title = {{MVSplat: Efficient 3D Gaussian Splatting from Sparse Multi-View Images}},
  author = {Yuedong Chen and Haofei Xu and Chuanxia Zheng and Bohan Zhuang and Marc Pollefeys and Andreas Geiger and Tat-Jen Cham and Jianfei Cai},
  booktitle = {European Conference on Computer Vision},
  year = {2024},
  eprint = {2403.14627},
  archivePrefix = {arXiv},
  url = {https://arxiv.org/abs/2403.14627}
}

@article{rayzer,
  title = {{RayZer: A Self-supervised Large View Synthesis Model}},
  author = {Hanwen Jiang and Hao Tan and Peng Wang and Haian Jin and Yue Zhao and Sai Bi and Kai Zhang and Fujun Luan and Kalyan Sunkavalli and Qixing Huang and Georgios Pavlakos},
  journal = {arXiv preprint arXiv:2505.00702},
  year = {2025},
  eprint = {2505.00702},
  archivePrefix = {arXiv},
  url = {https://arxiv.org/abs/2505.00702}
}

@article{nutworld,
  title = {{Seeing World Dynamics in a Nutshell}},
  author = {Qiuhong Shen and Xuanyu Yi and Mingbao Lin and Hanwang Zhang and Shuicheng Yan and Xinchao Wang},
  journal = {arXiv preprint arXiv:2502.03465},
  year = {2025},
  eprint = {2502.03465},
  archivePrefix = {arXiv},
  url = {https://arxiv.org/abs/2502.03465}
}

@article{dgslrm,
  title = {{DGS-LRM: Real-Time Deformable 3D Gaussian Reconstruction From Monocular Videos}},
  author = {Chieh Hubert Lin and Zhaoyang Lv and Songyin Wu and Zhen Xu and Thu Nguyen-Phuoc and Hung-Yu Tseng and Julian Straub and Numair Khan and Lei Xiao and Ming-Hsuan Yang and Yuheng Ren and Richard Newcombe and Zhao Dong and Zhengqin Li},
  journal = {arXiv preprint arXiv:2506.09997},
  year = {2025},
  eprint = {2506.09997},
  archivePrefix = {arXiv},
  url = {https://arxiv.org/abs/2506.09997}
}

@article{btimer,
  title = {{Feed-Forward Bullet-Time Reconstruction of Dynamic Scenes from Monocular Videos}},
  author = {Hanxue Liang and Jiawei Ren and Ashkan Mirzaei and Antonio Torralba and Ziwei Liu and Igor Gilitschenski and Sanja Fidler and Cengiz Oztireli and Huan Ling and Zan Gojcic and Jiahui Huang},
  journal = {arXiv preprint arXiv:2412.03526},
  year = {2024},
  eprint = {2412.03526},
  archivePrefix = {arXiv},
  url = {https://arxiv.org/abs/2412.03526}
}

@inproceedings{4dgs,
  title = {{4D Gaussian Splatting for Real-Time Dynamic Scene Rendering}},
  author = {Guanjun Wu and Taoran Yi and Jiemin Fang and Lingxi Xie and Xiaopeng Zhang and Wei Wei and Wenyu Liu and Qi Tian and Xinggang Wang},
  booktitle = {Proceedings of the IEEE/CVF Conference on Computer Vision and Pattern Recognition},
  year = {2024},
  eprint = {2310.08528},
  archivePrefix = {arXiv},
  url = {https://arxiv.org/abs/2310.08528}
}

@inproceedings{shapeofmotion,
  title = {{Shape of Motion: 4D Reconstruction from a Single Video}},
  author = {Qianqian Wang and Vickie Ye and Hang Gao and Weijia Zeng and Jake Austin and Zhengqi Li and Angjoo Kanazawa},
  booktitle = {Proceedings of the IEEE/CVF International Conference on Computer Vision},
  year = {2025},
  eprint = {2407.13764},
  archivePrefix = {arXiv},
  url = {https://arxiv.org/abs/2407.13764}
}

@inproceedings{d4rt,
  title = {{Efficiently Reconstructing Dynamic Scenes One D4RT at a Time}},
  author = {Chuhan Zhang and Guillaume Le Moing and Skanda Koppula and Ignacio Rocco and Liliane Momeni and Junyu Xie and Shuyang Sun and Rahul Sukthankar and Jo{\"e}lle K. Barral and Raia Hadsell and Zoubin Ghahramani and Andrew Zisserman and Junlin Zhang and Mehdi S. M. Sajjadi},
  booktitle = {Proceedings of the IEEE/CVF Conference on Computer Vision and Pattern Recognition},
  year = {2026},
  eprint = {2512.08924},
  archivePrefix = {arXiv},
  url = {https://arxiv.org/abs/2512.08924}
}

@inproceedings{4rc,
  title = {{4RC: 4D Reconstruction via Conditional Querying Anytime and Anywhere}},
  author = {Yihang Luo and Shangchen Zhou and Yushi Lan and Xingang Pan and Chen Change Loy},
  booktitle = {International Conference on Machine Learning},
  year = {2026},
  url = {https://yihangluo.com/projects/4RC/}
}

@article{omnix,
  title = {{OmniX: Any-view and Any-time 4D Reconstruction via Feed-forward Trajectory Fields}},
  author = {Yanqin Jiang and Tengfei Wang and Zhengwei Wang and Chenjie Cao and Junta Wu and Wenhan Luo and Weiming Hu and Jin Gao and Chunchao Guo},
  journal = {arXiv preprint arXiv:2607.10840},
  year = {2026},
  eprint = {2607.10840},
  archivePrefix = {arXiv},
  url = {https://arxiv.org/abs/2607.10840}
}

@article{sm4rt,
  title = {{SM4RT: Learning Structured Motion Geometry for 4D Reconstruction}},
  author = {Shing Ho J. Lin and Wenzhao Zheng and Dong Zhuo and Yuqi Wu and Jie Zhou and Jiwen Lu},
  journal = {arXiv preprint arXiv:2607.22534},
  year = {2026},
  eprint = {2607.22534},
  archivePrefix = {arXiv},
  url = {https://arxiv.org/abs/2607.22534}
}

@inproceedings{bai2025syncammaster,
  title = {{SynCamMaster}: Synchronizing Multi-Camera Video Generation from Diverse Viewpoints},
  author = {Bai, Jianhong and Xia, Menghan and Wang, Xintao and Yuan, Ziyang and Fu, Xiao and Liu, Zuozhu and Hu, Haoji and Wan, Pengfei and Zhang, Di},
  booktitle = {International Conference on Learning Representations},
  year = {2025},
  url = {https://arxiv.org/abs/2412.07760}
}

@inproceedings{grauman2024egoexo4d,
  title = {{Ego-Exo4D}: Understanding Skilled Human Activity from First- and Third-Person Perspectives},
  author = {Grauman, Kristen and Westbury, Andrew and Torresani, Lorenzo and Kitani, Kris and Malik, Jitendra and others},
  booktitle = {Proceedings of the IEEE/CVF Conference on Computer Vision and Pattern Recognition},
  year = {2024},
  url = {https://arxiv.org/abs/2311.18259}
}

@misc{cao2026acedata0,
  title = {{ACE-Data-0}: Human-Centric Ambient Capture as Embodied Data Engine},
  author = {Cao, Yukang and Xie, Haozhe and Wen, Beichen and Yao, Runmao and Liu, Yinghao and Huang, Yue and Liao, Zhichao and Wang, Yunxiang and Liu, Haiheng and Tian, Xingshun and Su, Dawei and Zhuo, Long and Tao, Dacheng and Wang, Xiaogang and Pan, Liang and Liu, Ziwei},
  year = {2026},
  eprint = {2607.28625},
  archivePrefix = {arXiv},
  primaryClass = {cs.CV},
  url = {https://arxiv.org/abs/2607.28625}
}

@article{zhou2018stereomagnification,
  title = {Stereo Magnification: Learning View Synthesis Using Multiplane Images},
  author = {Zhou, Tinghui and Tucker, Richard and Flynn, John and Fyffe, Graham and Snavely, Noah},
  journal = {ACM Transactions on Graphics},
  volume = {37},
  year = {2018},
  url = {https://research.google/pubs/stereo-magnification-learning-view-synthesis-using-multiplane-images/}
}

@inproceedings{ling2024dl3dv,
  title = {{DL3DV-10K}: A Large-Scale Scene Dataset for Deep Learning-Based {3D} Vision},
  author = {Ling, Lu and Sheng, Yichen and Tu, Zhi and Zhao, Wentian and Xin, Cheng and Wan, Kun and Yu, Lantao and Guo, Qianyu and Yu, Zixun and Lu, Yawen and others},
  booktitle = {Proceedings of the IEEE/CVF Conference on Computer Vision and Pattern Recognition},
  pages = {22160--22169},
  year = {2024},
  url = {https://dl3dv-10k.github.io/DL3DV-10K/}
}

@inproceedings{liu2021infinitenature,
  title = {Infinite Nature: Perpetual View Generation of Natural Scenes from a Single Image},
  author = {Liu, Andrew and Tucker, Richard and Jampani, Varun and Makadia, Ameesh and Snavely, Noah and Kanazawa, Angjoo},
  booktitle = {Proceedings of the IEEE/CVF International Conference on Computer Vision},
  year = {2021},
  url = {https://infinite-nature.github.io/}
}

@inproceedings{perazzi2016davis,
  title = {A Benchmark Dataset and Evaluation Methodology for Video Object Segmentation},
  author = {Perazzi, Federico and Pont-Tuset, Jordi and McWilliams, Brian and Van Gool, Luc and Gross, Markus and Sorkine-Hornung, Alexander},
  booktitle = {Proceedings of the IEEE Conference on Computer Vision and Pattern Recognition},
  year = {2016},
  url = {https://davischallenge.org/}
}

@inproceedings{li2022neural3dvideo,
  title = {Neural {3D} Video Synthesis from Multi-View Video},
  author = {Li, Tianye and Slavcheva, Mira and Zollhoefer, Michael and Green, Simon and Lassner, Christoph and Kim, Changil and Schmidt, Tanner and Lovegrove, Steven and Goesele, Michael and Newcombe, Richard and Lv, Zhaoyang},
  booktitle = {Proceedings of the IEEE/CVF Conference on Computer Vision and Pattern Recognition},
  year = {2022},
  url = {https://neural-3d-video.github.io/}
}

@inproceedings{jin2025lvsm,
  title = {{LVSM}: A Large View Synthesis Model with Minimal {3D} Inductive Bias},
  author = {Jin, Haian and Jiang, Hanwen and Tan, Hao and Zhang, Kai and Bi, Sai and Zhang, Tianyuan and Luan, Fujun and Snavely, Noah and Xu, Zexiang},
  booktitle = {International Conference on Learning Representations},
  year = {2025},
  url = {https://arxiv.org/abs/2410.17242}
}

@inproceedings{szymanowicz2026lagernvs,
  title = {{LagerNVS}: Latent Geometry for Fully Neural Real-Time Novel View Synthesis},
  author = {Szymanowicz, Stanislaw and Chen, Minghao and Wang, Jianyuan and Rupprecht, Christian and Vedaldi, Andrea},
  booktitle = {Proceedings of the IEEE/CVF Conference on Computer Vision and Pattern Recognition},
  year = {2026},
  url = {https://arxiv.org/abs/2603.20176}
}

@inproceedings{xu2025fourDGT,
  title = {{4DGT}: Learning a {4D} Gaussian Transformer Using Real-World Monocular Videos},
  author = {Xu, Zhen and Li, Zhengqin and Dong, Zhao and Zhou, Xiaowei and Newcombe, Richard and Lv, Zhaoyang},
  booktitle = {Advances in Neural Information Processing Systems},
  year = {2025},
  url = {https://arxiv.org/abs/2506.08015}
}

@inproceedings{lin2026movies,
  title = {{MoVieS}: Motion-Aware {4D} Dynamic View Synthesis in One Second},
  author = {Lin, Chenguo and Lin, Yuchen and Pan, Panwang and Yu, Yifan and Hu, Tao and Yan, Honglei and Fragkiadaki, Katerina and Mu, Yadong},
  booktitle = {Proceedings of the IEEE/CVF Conference on Computer Vision and Pattern Recognition},
  year = {2026},
  url = {https://arxiv.org/abs/2507.10065}
}

@misc{yang2026neoverse,
  title = {{NeoVerse}: Enhancing {4D} World Model with In-the-Wild Monocular Videos},
  author = {Yang, Yuxue and Fan, Lue and Shi, Ziqi and Peng, Junran and Wang, Feng and Zhang, Zhaoxiang},
  year = {2026},
  eprint = {2601.00393},
  archivePrefix = {arXiv},
  primaryClass = {cs.CV},
  url = {https://arxiv.org/abs/2601.00393}
}

@misc{kim2026c4g,
  title = {Learning Global Motion with Compact Gaussians for Feed-Forward {4D} Reconstruction},
  author = {Kim, Mungyeom and Jeon, Minkyeong and An, Honggyu and Jung, Jaewoo and Ko, Hyuna and Han, Jisang and Yu, Hyeonseo and Shin, Donghwan and Hong, Sunghwan and Narihira, Takuya and Fukuda, Kazumi and Mitsufuji, Yuki and Kim, Seungryong},
  year = {2026},
  eprint = {2605.31595},
  archivePrefix = {arXiv},
  primaryClass = {cs.CV},
  url = {https://arxiv.org/abs/2605.31595}
}

@article{balice2026nopo4d,
  title         = {No Pose, No Problem in {4D}: Feed-Forward Dynamic Gaussians from Unposed Multi-View Videos},
  author        = {Balice, Matteo and K{\"u}nzi, Yanik and Zhang, Chenyangguang
                   and Matteucci, Matteo and Pollefeys, Marc and Hong, Sunghwan},
  journal       = {arXiv preprint arXiv:2605.22190},
  year          = {2026},
  eprint        = {2605.22190},
  archivePrefix = {arXiv},
  primaryClass  = {cs.CV},
  url           = {https://arxiv.org/abs/2605.22190}
}

@article{wang2004ssim,
  title = {Image Quality Assessment: From Error Visibility to Structural Similarity},
  author = {Wang, Zhou and Bovik, Alan C. and Sheikh, Hamid R. and Simoncelli, Eero P.},
  journal = {IEEE Transactions on Image Processing},
  volume = {13},
  number = {4},
  pages = {600--612},
  year = {2004},
  url = {https://ece.uwaterloo.ca/~z70wang/research/ssim/}
}

@inproceedings{hu2022lora,
  title = {{LoRA}: Low-Rank Adaptation of Large Language Models},
  author = {Hu, Edward J. and Shen, Yelong and Wallis, Phillip and Allen-Zhu, Zeyuan and Li, Yuanzhi and Wang, Shean and Wang, Lu and Chen, Weizhu},
  booktitle = {International Conference on Learning Representations},
  year = {2022},
  url = {https://arxiv.org/abs/2106.09685}
}

@article{huang2025vipe,
  title         = {{ViPE}: Video Pose Engine for {3D} Geometric Perception},
  author        = {Huang, Jiahui and Zhou, Qunjie and Rabeti, Hesam
                   and Korovko, Aleksandr and Ling, Huan and Ren, Xuanchi
                   and Shen, Tianchang and Gao, Jun and Slepichev, Dmitry
                   and Lin, Chen-Hsuan and Ren, Jiawei and Xie, Kevin
                   and Biswas, Joydeep and Leal-Taixe, Laura and Fidler, Sanja},
  journal       = {arXiv preprint arXiv:2508.10934},
  year          = {2025},
  eprint        = {2508.10934},
  archivePrefix = {arXiv},
  primaryClass  = {cs.CV},
  url           = {https://arxiv.org/abs/2508.10934}
}

@inproceedings{srt,
  title     = {Scene Representation Transformer: Geometry-Free Novel View Synthesis Through Set-Latent Scene Representations},
  author    = {Sajjadi, Mehdi S. M. and Meyer, Henning and Pot, Etienne
               and Bergmann, Urs and Greff, Klaus and Radwan, Noha
               and Vora, Suhani and Lu{\v{c}}i{\'c}, Mario and Duckworth, Daniel
               and Dosovitskiy, Alexey and Uszkoreit, Jakob
               and Funkhouser, Thomas and Tagliasacchi, Andrea},
  booktitle = {Proceedings of the IEEE/CVF Conference on Computer Vision and Pattern Recognition (CVPR)},
  pages     = {6229--6238},
  year      = {2022},
  url       = {https://arxiv.org/abs/2111.13152}
}

@inproceedings{yang2025storm,
  title     = {{STORM}: Spatio-Temporal Reconstruction Model for Large-Scale Outdoor Scenes},
  author    = {Yang, Jiawei and Huang, Jiahui and Ivanovic, Boris
               and Chen, Yuxiao and Wang, Yan and Li, Boyi and You, Yurong
               and Sharma, Apoorva and Igl, Maximilian and Karkus, Peter
               and Xu, Danfei and Wang, Yue and Pavone, Marco},
  booktitle = {The Thirteenth International Conference on Learning Representations},
  year      = {2025},
  url       = {https://proceedings.iclr.cc/paper_files/paper/2025/hash/7dee643a6c5abcdafee51496420c84dc-Abstract-Conference.html}
}

@inproceedings{shi2026unisplat,
  title={UniSplat: Unified Spatio-Temporal Fusion via 3D Latent Scaffolds for Dynamic Driving Scene Reconstruction},
  author={Chen Shi and Shaoshuai Shi and Xiaoyang Lyu and Chunyang Liu and Kehua Sheng and Bo Zhang and Li Jiang},
  booktitle={The Fourteenth International Conference on Learning Representations},
  year={2026},
  url={https://openreview.net/forum?id=Ng2VDbKD4r}
}

@article{pumarola2020d,
  title={D-NeRF: Neural Radiance Fields for Dynamic Scenes},
  author={Pumarola, Albert and Corona, Enric and Pons-Moll, Gerard and Moreno-Noguer, Francesc},
  journal={arXiv preprint arXiv:2011.13961},
  year={2020}
}

@inproceedings{kratimenos2024dynmf,
  title = {{DynMF}: Neural Motion Factorization for Real-Time Dynamic View Synthesis with {3D} Gaussian Splatting},
  author = {Kratimenos, Agelos and Lei, Jiahui and Daniilidis, Kostas},
  booktitle = {European Conference on Computer Vision},
  year = {2024}
}

@article{broxton2020immersive,
  title = {Immersive Light Field Video with a Layered Mesh Representation},
  author = {Broxton, Michael and Flynn, John and Overbeck, Ryan and Erickson, Daniel and Hedman, Peter and DuVall, Matthew and Dourgarian, Jason and Busch, Jay and Whalen, Matt and Debevec, Paul},
  journal = {ACM Transactions on Graphics},
  volume = {39},
  number = {4},
  pages = {86:1--86:15},
  year = {2020},
  publisher = {ACM},
  doi = {10.1145/3386569.3392485}
}

@inproceedings{zheng2024PKU-DyMVHumans,
  title = {{PKU-DyMVHumans}: A Multi-View Video Benchmark for High-Fidelity Dynamic Human Modeling},
  author = {Zheng, Xiaoyun and Liao, Liwei and Li, Xufeng and Jiao, Jianbo and Wang, Rongjie and Gao, Feng and Wang, Shiqi and Wang, Ronggang},
  booktitle = {Proceedings of the IEEE/CVF Conference on Computer Vision and Pattern Recognition},
  year = {2024}
}

@article{baruch2021arkitscenes,
  title={Arkitscenes: A diverse real-world dataset for 3d indoor scene understanding using mobile rgb-d data},
  author={Baruch, Gilad and Chen, Zhuoyuan and Dehghan, Afshin and Dimry, Tal and Feigin, Yuri and Fu, Peter and Gebauer, Thomas and Joffe, Brandon and Kurz, Daniel and Schwartz, Arik and others},
  journal={arXiv preprint arXiv:2111.08897},
  year={2021}
}

@inproceedings{akhter2008nonrigid,
  author = {Akhter, Ijaz and Sheikh, Yaser and Khan, Sohaib and Kanade, Takeo},
  title = {Nonrigid Structure from Motion in Trajectory Space},
  booktitle = {Advances in Neural Information Processing Systems},
  editor = {Koller, D. and Schuurmans, D. and Bengio, Y. and Bottou, L.},
  publisher = {Curran Associates, Inc.},
  volume = {21},
  year = {2008},
  url = {https://proceedings.neurips.cc/paper_files/paper/2008/file/dc82d632c9fcecb0778afbc7924494a6-Paper.pdf}
}

@inproceedings{zhang2018perceptual,
  title={The Unreasonable Effectiveness of Deep Features as a Perceptual Metric},
  author={Zhang, Richard and Isola, Phillip and Efros, Alexei A and Shechtman, Eli and Wang, Oliver},
  booktitle={IEEE Conference on Computer Vision and Pattern Recognition (CVPR)},
  pages={586--595},
  year={2018}
}

@inproceedings{rockwell2025dynpose,
  title={Dynamic Camera Poses and Where to Find Them},
  author={Rockwell, Chris and Tung, Joseph and Lin, Tsung-Yi and Liu, Ming-Yu and Fouhey, David F. and Lin, Chen-Hsuan},
  booktitle={IEEE/CVF Conference on Computer Vision and Pattern Recognition (CVPR)},
  year={2025}
}

@inproceedings{chen2026wildrayzer,
  title     = {WildRayZer: Self-supervised Large View Synthesis in Dynamic Environments},
  author    = {Chen, Xuweiyi and Zhou, Wentao and Cheng, Zezhou},
  booktitle = {Proceedings of the IEEE/CVF Conference on Computer Vision and Pattern Recognition (CVPR)},
  note      = {Highlight},
  year      = {2026},
}

@article{jiang2025anysplat,
  title={Anysplat: Feed-forward 3d gaussian splatting from unconstrained views},
  author={Jiang, Lihan and Mao, Yucheng and Xu, Linning and Lu, Tao and Ren, Kerui and Jin, Yichen and Xu, Xudong and Yu, Mulin and Pang, Jiangmiao and Zhao, Feng and others},
  journal={ACM Transactions on Graphics (TOG)},
  volume={44},
  number={6},
  pages={1--16},
  year={2025},
  publisher={ACM New York, NY, USA}
}

@inproceedings{xu2024depthsplat,
  title   = {DepthSplat: Connecting Gaussian Splatting and Depth},
  author  = {Xu, Haofei and Peng, Songyou and Wang, Fangjinhua and Blum, Hermann and Barath, Daniel and Geiger, Andreas and Pollefeys, Marc},
  booktitle={CVPR},
  year={2025}
}

@inproceedings{fridovichkeil2023kplanes,
  author    = {Fridovich-Keil, Sara and Meanti, Giacomo and
               Warburg, Frederik Rahb{\ae}k and Recht, Benjamin and Kanazawa, Angjoo},
  title     = {K-Planes: Explicit Radiance Fields in Space, Time, and Appearance},
  booktitle = {Proceedings of the IEEE/CVF Conference on Computer Vision and Pattern Recognition},
  pages     = {12479--12488},
  year      = {2023},
  doi       = {10.1109/CVPR52729.2023.01201}
}

@inproceedings{cao2023hexplane,
  author    = {Cao, Ang and Johnson, Justin},
  title     = {HexPlane: A Fast Representation for Dynamic Scenes},
  booktitle = {Proceedings of the IEEE/CVF Conference on Computer Vision and Pattern Recognition},
  pages     = {130--141},
  year      = {2023},
  doi       = {10.1109/CVPR52729.2023.00021}
}

@inproceedings{shao2023tensor4d,
  author    = {Shao, Ruizhi and Zheng, Zerong and Tu, Hanzhang and
               Liu, Boning and Zhang, Hongwen and Liu, Yebin},
  title     = {Tensor4D: Efficient Neural 4D Decomposition for High-Fidelity
               Dynamic Reconstruction and Rendering},
  booktitle = {Proceedings of the IEEE/CVF Conference on Computer Vision and Pattern Recognition},
  pages     = {16632--16642},
  year      = {2023},
  doi       = {10.1109/CVPR52729.2023.01596}
}

@inproceedings{prestel2026rayder,
  author    = {Prestel, Ulrich and Baumann, Stefan Andreas and
               Stracke, Nick and Ommer, Bj{\"o}rn},
  title     = {{RayDer}: Scalable Self-Supervised Novel View Synthesis
               from Real-World Video},
  booktitle = {Computer Vision -- ECCV 2026},
  year      = {2026},
  pages     = {558--578},
  publisher = {Springer},
  doi       = {10.1007/978-3-032-37044-0_31}
}

@inproceedings{kulhanek2022viewformer,
  author    = {Kulh{\'a}nek, Jon{\'a}{\v{s}} and Derner, Erik and
               Sattler, Torsten and Babu{\v{s}}ka, Robert},
  title     = {{ViewFormer}: {NeRF}-Free Neural Rendering from Few Images
               Using Transformers},
  booktitle = {Computer Vision -- ECCV 2022},
  year      = {2022},
  pages     = {198--216},
  doi       = {10.1007/978-3-031-19784-0_12}
}

@inproceedings{wang2021ibrnet,
  author    = {Wang, Qianqian and Wang, Zhicheng and Genova, Kyle and
               Srinivasan, Pratul P. and Zhou, Howard and Barron, Jonathan T. and
               Martin-Brualla, Ricardo and Snavely, Noah and Funkhouser, Thomas},
  title     = {{IBRNet}: Learning Multi-View Image-Based Rendering},
  booktitle = {Proceedings of the IEEE/CVF Conference on Computer Vision
               and Pattern Recognition (CVPR)},
  year      = {2021},
  pages     = {4690--4699},
  url       = {https://openaccess.thecvf.com/content/CVPR2021/html/Wang_IBRNet_Learning_Multi-View_Image-Based_Rendering_CVPR_2021_paper.html}
}

@inproceedings{johari2022geonerf,
  author    = {Johari, Mohammad Mahdi and Lepoittevin, Yann and Fleuret, Fran\c{c}ois},
  title     = {{GeoNeRF}: Generalizing {NeRF} With Geometry Priors},
  booktitle = {Proceedings of the IEEE/CVF Conference on Computer Vision
               and Pattern Recognition (CVPR)},
  year      = {2022},
  pages     = {18365--18375},
  url       = {https://openaccess.thecvf.com/content/CVPR2022/html/Johari_GeoNeRF_Generalizing_NeRF_With_Geometry_Priors_CVPR_2022_paper.html}
}

@inproceedings{xu2026unsyncedgs,
  author    = {Xu, Zhixin and Zhou, Hengyu and Liu, Yuan and Xue, Wenhan and
               Pan, Hao and Wang, Wenping and Wang, Bin},
  title     = {Dynamic Gaussian Scene Reconstruction from Unsynchronized Videos},
  booktitle = {Proceedings of the AAAI Conference on Artificial Intelligence},
  year      = {2026},
  volume    = {40},
  pages     = {11469--11477},
  doi       = {10.1609/aaai.v40i14.38129},
  url       = {https://ojs.aaai.org/index.php/AAAI/article/view/38129}
}

@inproceedings{choi2025humancalibration,
  author    = {Choi, Changwoon and Kim, Jeongjun and Cha, Geonho and
               Kim, Minkwan and Wee, Dongyoon and Kim, Young Min},
  title     = {Humans as a Calibration Pattern: Dynamic {3D} Scene
               Reconstruction from Unsynchronized and Uncalibrated Videos},
  booktitle = {Proceedings of the IEEE/CVF International Conference on
               Computer Vision (ICCV)},
  year      = {2025},
  pages     = {6598--6608},
  url       = {https://openaccess.thecvf.com/content/ICCV2025/html/Choi_Humans_as_a_Calibration_Pattern_Dynamic_3D_Scene_Reconstruction_from_ICCV_2025_paper.html}
}

@inproceedings{yoon2020coherentdepths,
  author    = {Yoon, Jae Shin and Kim, Kihwan and Gallo, Orazio and
               Park, Hyun Soo and Kautz, Jan},
  title     = {Novel View Synthesis of Dynamic Scenes With Globally
               Coherent Depths From a Monocular Camera},
  booktitle = {Proceedings of the IEEE/CVF Conference on Computer Vision
               and Pattern Recognition (CVPR)},
  year      = {2020},
  pages     = {5335--5344},
  url       = {https://openaccess.thecvf.com/content_CVPR_2020/html/Yoon_Novel_View_Synthesis_of_Dynamic_Scenes_With_Globally_Coherent_Depths_From_a_Monocular_Camera_CVPR_2020_paper.html}
}

@inproceedings{xian2021spacetime,
  author    = {Xian, Wenqi and Huang, Jia-Bin and Kopf, Johannes and Kim, Changil},
  title     = {Space-Time Neural Irradiance Fields for Free-Viewpoint Video},
  booktitle = {Proceedings of the IEEE/CVF Conference on Computer Vision
               and Pattern Recognition (CVPR)},
  year      = {2021},
  pages     = {9421--9431},
  url       = {https://openaccess.thecvf.com/content/CVPR2021/html/Xian_Space-Time_Neural_Irradiance_Fields_for_Free-Viewpoint_Video_CVPR_2021_paper.html}
}

@inproceedings{huang2026spacetimepilot,
  author        = {Huang, Zhening and Jeong, Hyeonho and Chen, Xuelin and
                   Gryaditskaya, Yulia and Wang, Tuanfeng Y. and Lasenby, Joan and
                   Huang, Chun-Hao},
  title         = {{SpaceTimePilot}: Generative Rendering of Dynamic Scenes
                   Across Space and Time},
  booktitle     = {Proceedings of the IEEE/CVF Conference on Computer Vision
                   and Pattern Recognition (CVPR)},
  year          = {2026},
  pages         = {11218--11228},
  eprint        = {2512.25075},
  archivePrefix = {arXiv},
  url           = {https://openaccess.thecvf.com/content/CVPR2026/html/Huang_SpaceTimePilot_Generative_Rendering_of_Dynamic_Scenes_Across_Space_and_Time_CVPR_2026_paper.html}
}

@inproceedings{liu2022neuray,
  author    = {Liu, Yuan and Peng, Sida and Liu, Lingjie and Wang, Qianqian
               and Wang, Peng and Theobalt, Christian and Zhou, Xiaowei
               and Wang, Wenping},
  title     = {Neural Rays for Occlusion-Aware Image-Based Rendering},
  booktitle = {Proceedings of the IEEE/CVF Conference on Computer Vision
               and Pattern Recognition (CVPR)},
  year      = {2022},
  pages     = {7824--7833},
  url       = {https://openaccess.thecvf.com/content/CVPR2022/html/Liu_Neural_Rays_for_Occlusion-Aware_Image-Based_Rendering_CVPR_2022_paper.html}
}

@inproceedings{li2023dynibar,
  author    = {Li, Zhengqi and Wang, Qianqian and Cole, Forrester and
               Tucker, Richard and Snavely, Noah},
  title     = {{DynIBaR}: Neural Dynamic Image-Based Rendering},
  booktitle = {Proceedings of the IEEE/CVF Conference on Computer Vision
               and Pattern Recognition (CVPR)},
  year      = {2023},
  pages     = {4273--4284},
  url       = {https://openaccess.thecvf.com/content/CVPR2023/html/Li_DynIBaR_Neural_Dynamic_Image-Based_Rendering_CVPR_2023_paper.html}
}

@inproceedings{kim2024syncnerf,
  author    = {Kim, Seoha and Bae, Jeongmin and Yun, Youngsik and
               Lee, Hahyun and Bang, Gun and Uh, Youngjung},
  title     = {{Sync-NeRF}: Generalizing Dynamic {NeRFs} to Unsynchronized Videos},
  booktitle = {Proceedings of the AAAI Conference on Artificial Intelligence},
  year      = {2024},
  volume    = {38},
  pages     = {2777--2785},
  doi       = {10.1609/aaai.v38i3.28057},
  url       = {https://ojs.aaai.org/index.php/AAAI/article/view/28057}
}

@inproceedings{lee2026synctrack4d,
  author    = {Lee, Yonghan and Huang, Tsung-Wei and Gehlot, Shiv and
               Choi, Jaehoon and Su, Guan-Ming and Manocha, Dinesh},
  title     = {{SyncTrack4D}: Cross-Video Motion Alignment and Video
               Synchronization with Multi-Video {4D} Gaussian Splatting},
  booktitle = {Proceedings of the IEEE/CVF Conference on Computer Vision
               and Pattern Recognition (CVPR) Findings},
  year      = {2026},
  pages     = {77--87},
  url       = {https://openaccess.thecvf.com/content/CVPR2026F/html/Lee_SyncTrack4D_Cross-Video_Motion_Alignment_and_Video_Synchronization_with_Multi-Video_4D_CVPRF_2026_paper.html}
}

@inproceedings{li2021nsff,
  author    = {Li, Zhengqi and Niklaus, Simon and Snavely, Noah and Wang, Oliver},
  title     = {Neural Scene Flow Fields for Space-Time View Synthesis
               of Dynamic Scenes},
  booktitle = {Proceedings of the IEEE/CVF Conference on Computer Vision
               and Pattern Recognition (CVPR)},
  year      = {2021},
  pages     = {6498--6508},
  url       = {https://openaccess.thecvf.com/content/CVPR2021/html/Li_Neural_Scene_Flow_Fields_for_Space-Time_View_Synthesis_of_Dynamic_CVPR_2021_paper.html}
}

@inproceedings{gao2022dycheck,
  author    = {Gao, Hang and Li, Ruilong and Tulsiani, Shubham and
               Russell, Bryan and Kanazawa, Angjoo},
  title     = {Monocular Dynamic View Synthesis: A Reality Check},
  booktitle = {Advances in Neural Information Processing Systems},
  year      = {2022},
  volume    = {35},
  pages     = {33768--33780},
  doi       = {10.52202/068431-2447},
  url       = {https://proceedings.neurips.cc/paper_files/paper/2022/hash/dab5a29f6614ec47ea0ca85c140226fd-Abstract-Conference.html}
}

@inproceedings{watson2025controlling,
  author        = {Watson, Daniel and Saxena, Saurabh and Li, Lala and
                   Tagliasacchi, Andrea and Fleet, David J.},
  title         = {Controlling Space and Time with Diffusion Models},
  booktitle     = {International Conference on Learning Representations (ICLR)},
  year          = {2025},
  eprint        = {2407.07860},
  archivePrefix = {arXiv},
  url           = {https://proceedings.iclr.cc/paper_files/paper/2025/hash/ef62614753535977071395fb1f1435be-Abstract-Conference.html}
}

@inproceedings{wu2025cat4d,
  author        = {Wu, Rundi and Gao, Ruiqi and Poole, Ben and Trevithick, Alex
                   and Zheng, Changxi and Barron, Jonathan T. and Holynski, Aleksander},
  title         = {{CAT4D}: Create Anything in {4D} with Multi-View Video Diffusion Models},
  booktitle     = {Proceedings of the IEEE/CVF Conference on Computer Vision
                   and Pattern Recognition (CVPR)},
  year          = {2025},
  pages         = {26057--26068},
  eprint        = {2411.18613},
  archivePrefix = {arXiv},
  url           = {https://openaccess.thecvf.com/content/CVPR2025/html/Wu_CAT4D_Create_Anything_in_4D_with_Multi-View_Video_Diffusion_Models_CVPR_2025_paper.html}
}

\clearpage
\appendix
\raggedbottom
\setlength{\floatsep}{12pt plus 2pt minus 2pt}
\setlength{\textfloatsep}{14pt plus 2pt minus 2pt}
\setlength{\intextsep}{12pt plus 2pt minus 2pt}
\makeatletter
\setlength{\@fptop}{0pt}
\setlength{\@fpsep}{16pt}
\setlength{\@fpbot}{0pt plus 1fil}
\makeatother

\begingroup
\hypersetup{hidelinks}
\section*{Appendix Contents}
The appendix first examines the frozen spatial representation and the design of temporal adaptation (Sections~\ref{app:nav:1}--\ref{app:nav:9}), then presents implementation details and additional evaluations (Section~\ref{app:nav:10}).
\par\bigskip
\begingroup
\small
\setlength{\parindent}{0pt}
\setlength{\parskip}{5pt}
\addvspace{5pt}
\noindent\hyperref[app:nav:1]{\textbf{\ref*{app:nav:1}\quad Spatial Features under Dynamic Observations}}\dotfill\pageref*{app:nav:1}\par
\noindent\hspace*{1.5em}\hyperref[app:nav:2]{\ref*{app:nav:2}\quad Frozen Rendering with Mixed-Time Context}\dotfill\pageref*{app:nav:2}\par
\noindent\hspace*{1.5em}\hyperref[app:nav:3]{\ref*{app:nav:3}\quad Source-Aligned Queries}\dotfill\pageref*{app:nav:3}\par
\noindent\hspace*{1.5em}\hyperref[app:nav:4]{\ref*{app:nav:4}\quad Source-Feature Masking}\dotfill\pageref*{app:nav:4}\par
\noindent\hspace*{1.5em}\hyperref[app:nav:5]{\ref*{app:nav:5}\quad Implications for Temporal Adaptation}\dotfill\pageref*{app:nav:5}\par
\noindent\hspace*{1.5em}\hyperref[app:nav:6]{\ref*{app:nav:6}\quad Coefficient Magnitudes versus Actual Latent Updates}\dotfill\pageref*{app:nav:6}\par
\noindent\hspace*{1.5em}\hyperref[app:nav:7]{\ref*{app:nav:7}\quad Notation Clarification}\dotfill\pageref*{app:nav:7}\par
\addvspace{5pt}
\noindent\hyperref[app:nav:8]{\textbf{\ref*{app:nav:8}\quad Selecting Intermediate Features for Motion Modeling}}\dotfill\pageref*{app:nav:8}\par
\addvspace{5pt}
\noindent\hyperref[app:nav:9]{\textbf{\ref*{app:nav:9}\quad Empirical Structure and Rank of Latent Temporal Updates}}\dotfill\pageref*{app:nav:9}\par
\addvspace{5pt}
\noindent\hyperref[app:nav:10]{\textbf{\ref*{app:nav:10}\quad Implementation Details and Additional Evaluations}}\dotfill\pageref*{app:nav:10}\par
\noindent\hspace*{1.5em}\hyperref[app:nav:11]{\ref*{app:nav:11}\quad Architecture and Optimization}\dotfill\pageref*{app:nav:11}\par
\noindent\hspace*{1.5em}\hyperref[app:nav:12]{\ref*{app:nav:12}\quad Evaluation Protocol}\dotfill\pageref*{app:nav:12}\par
\noindent\hspace*{1.5em}\hyperref[app:nav:13]{\ref*{app:nav:13}\quad Ablation Studies and Sampling Sensitivity}\dotfill\pageref*{app:nav:13}\par
\noindent\hspace*{1.5em}\hyperref[app:nav:14]{\ref*{app:nav:14}\quad Inference Time and Peak Memory}\dotfill\pageref*{app:nav:14}\par
\noindent\hspace*{1.5em}\hyperref[app:nav:15]{\ref*{app:nav:15}\quad Additional Notes on Static-Scene Evaluation}\dotfill\pageref*{app:nav:15}\par
\endgroup
\endgroup

\clearpage
\section{Spatial Features under Dynamic Observations}
\label{app:nav:1}
\label{app:spatial}

LagerNVS~\citep{szymanowicz2026lagernvs} is trained for static novel-view synthesis, where all reference observations describe a common scene state. Dynamic observations violate this assumption because appearance changes caused by scene motion are mixed with changes caused by viewpoint. We use a series of rendering interventions to examine what remains accessible in the frozen representation. The analysis addresses two questions: whether the pretrained representation still provides a useful spatial prior, and whether it has already combined dynamic observations into a coherent target-time state. The results support a consistent interpretation: static content remains stable across reference observations, whereas dynamic content retains source-associated states that remain locally renderable. This behavior motivates the source-anchored temporal adaptation introduced in Sec.~3.3 of the main paper.

\subsection{Frozen Rendering with Mixed-Time Context}
\label{app:nav:2}

We first apply frozen LagerNVS directly to reference observations captured at different viewpoints and times, without providing timestamps or performing temporal adaptation. As shown in Fig.~\ref{fig:frozen_static} of the main paper, the static background is rendered consistently at the target views, while moving people are blurred or contain mixtures of incompatible poses. The pretrained representation therefore continues to support camera-conditioned rendering of static scene structure, but direct aggregation does not select a coherent state for dynamic content.

\begin{figure}[ht]
    \centering
    \includegraphics[width=\linewidth]{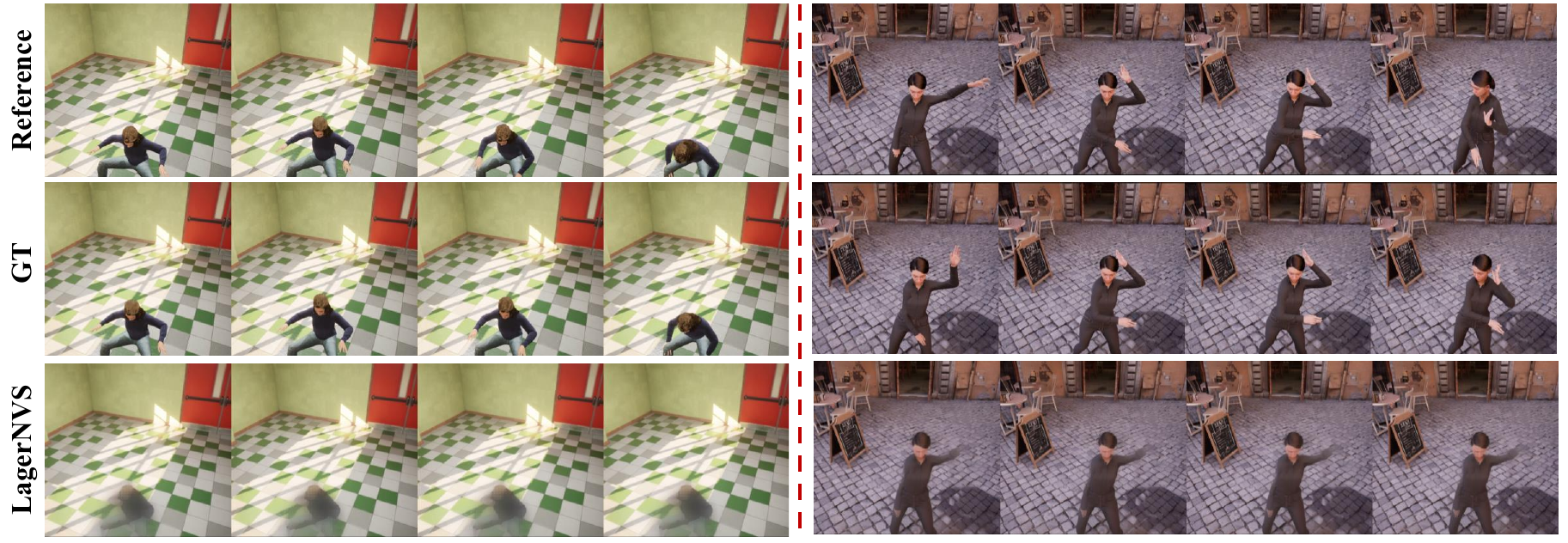}
    \caption{\textbf{Fixed-camera control.} The context observations share the same camera and differ only in scene time. Frozen LagerNVS preserves the static regions but averages the moving subject, showing that the failure persists after viewpoint variation is removed.}
    \label{fig:app_fixed_camera}
\end{figure}

Viewpoint variation is not the sole cause of this behavior. In Fig.~\ref{fig:app_fixed_camera}, all reference observations use a fixed camera while the scene changes over time. Frozen LagerNVS again preserves the static background but blends the moving subject. Removing viewpoint variation thus does not resolve the temporal inconsistency: the representation contains the observed dynamic states, but the static model has no target-time signal with which to reconcile them.

\subsection{Source-Aligned Queries}
\label{app:nav:3}

\begin{figure}[t]
    \centering
    \includegraphics[width=\linewidth]{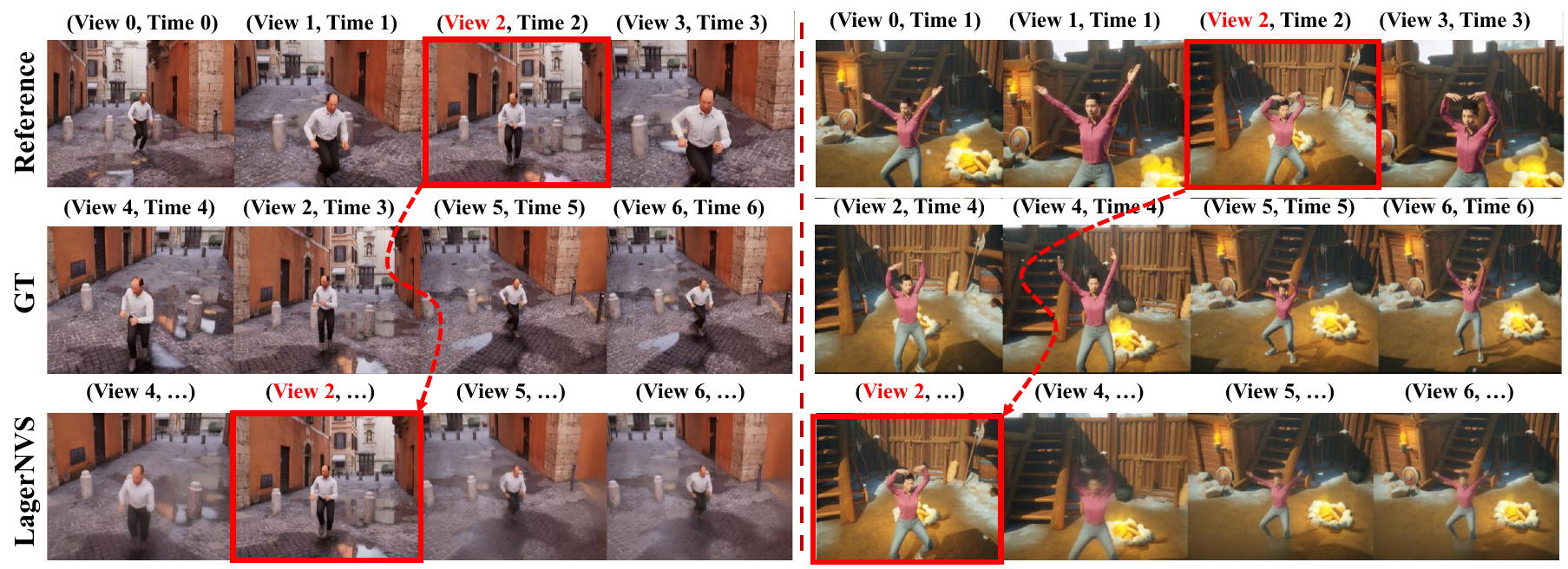}
    \caption{\textbf{Source-aligned camera queries.} The highlighted context observation supplies a camera used again as the target camera. Predictions at that camera become sharp and reproduce the source-associated dynamic state, while queries at other viewpoints continue to mix states from different times.}
    \label{fig:app_source_aligned}
\end{figure}

We next ask whether the blurred dynamic content reflects information loss or the coexistence of source-dependent states. Starting from the same mixed-time context, we set the target camera equal to one of the reference cameras, $\Pi^*=\Pi_s$. As shown in Fig.~\ref{fig:app_source_aligned}, the dynamic region becomes substantially sharper and follows the state visible in the camera-matched source. Repeating the intervention with different reference cameras produces the corresponding source-associated state. The frozen representation has therefore not simply discarded the dynamic content or collapsed all observations into a single average. Instead, source-specific appearance remains accessible to the renderer through the source-anchored spatial tokens.

\begin{figure}[t]
    \centering
    \includegraphics[width=0.72\linewidth]{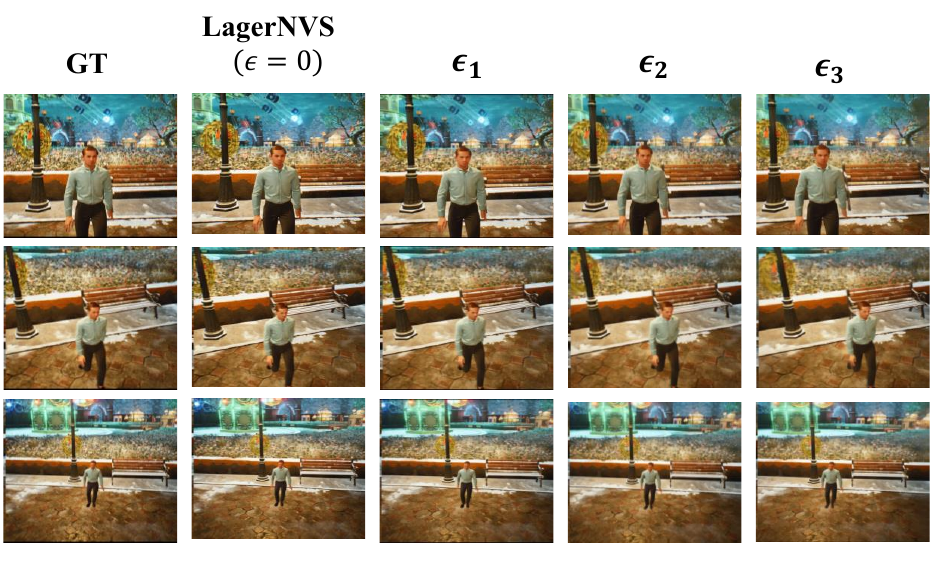}
    \caption{\textbf{Local perturbations around a source-aligned camera.} Starting from the matched camera ($\epsilon=0$), we perturb the target pose with increasing magnitude. The renderer changes the viewpoint while retaining the source-associated dynamic appearance, indicating that the effect extends beyond an exact camera match.}
    \label{fig:app_pose_perturbation}
\end{figure}

This effect is not restricted to exact camera matching. We perturb the target pose around the matched source camera,
\begin{equation}
    \widetilde{\Pi}_s=\Pi_s\oplus\Delta\Pi,
    \qquad \widetilde{\Pi}_s\neq\Pi_s,
\end{equation}
where $\oplus$ denotes applying a pose perturbation $\Delta\Pi$ to the source camera. We progressively increase the perturbation magnitude. Fig.~\ref{fig:app_pose_perturbation} shows that nearby views preserve the source-associated appearance while changing the rendered viewpoint. This rules out an explanation based only on exact image retrieval and indicates that the source state remains locally renderable around its observed camera.

\subsection{Source-Feature Masking}
\label{app:nav:4}

\begin{figure}[t]
    \centering
    \includegraphics[width=0.88\linewidth]{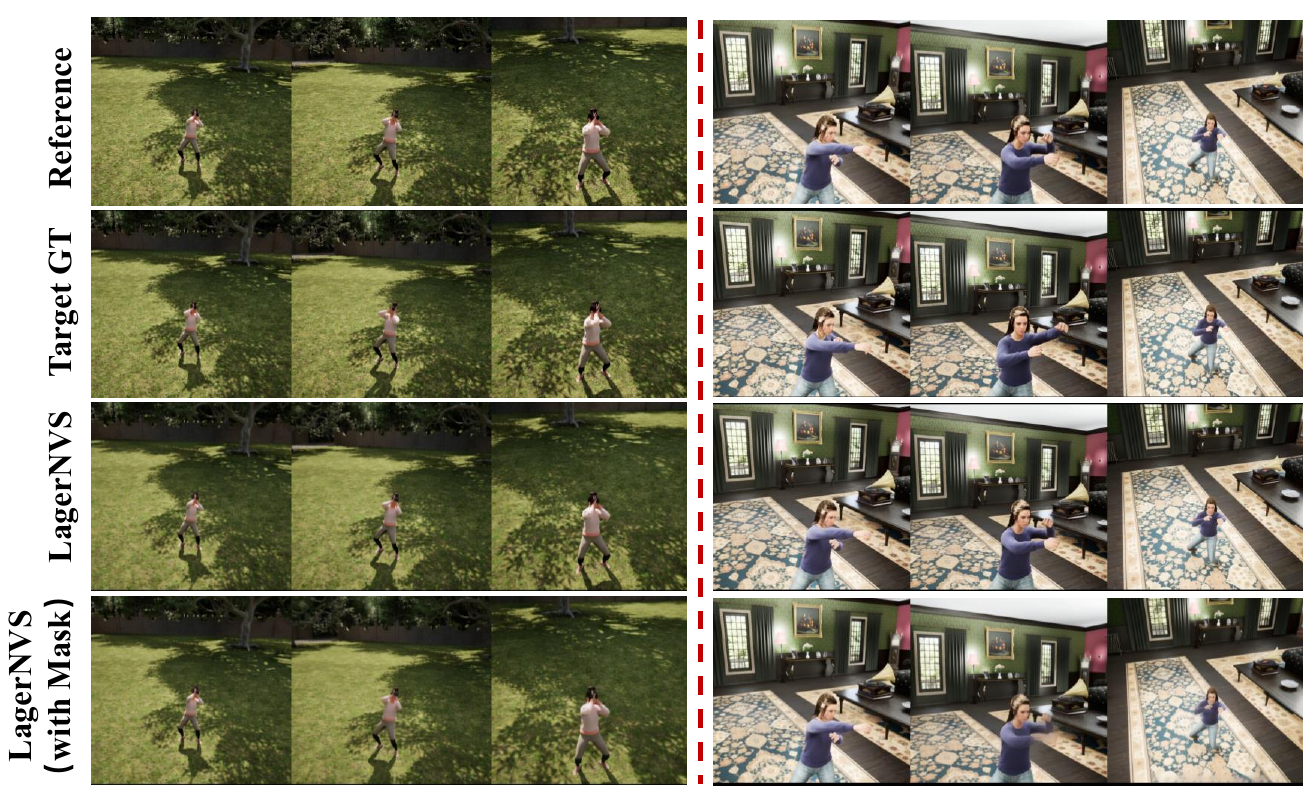}
    \caption{\textbf{Source-feature masking.} For each source-aligned query, the final row masks spatial tokens from all observations except the camera-matched source. The prediction remains close to the full-context LagerNVS output, including in the dynamic region, showing that the matched source tokens retain the source-associated state.}
    \label{fig:app_source_masking}
\end{figure}

Finally, we test whether the camera-matched source tokens are sufficient for this source-aligned behavior. For a query with $\Pi^*=\Pi_s$, we retain the spatial tokens $\mathbf{z}_{\mathrm{spa},s}$ from the matched observation and mask the tokens from the remaining observations before rendering. Fig.~\ref{fig:app_source_masking} shows that the masked prediction remains close to the full-context prediction in both static and dynamic regions. The corresponding source tokens thus retain most of the information used for source-aligned reconstruction. This intervention does not imply that other observations are unnecessary for novel viewpoints or occluded regions; it isolates where the visible source-associated state is stored.

\subsection{Implications for Temporal Adaptation}
\label{app:nav:5}

Taken together, these probes distinguish a useful spatial prior from a time-consistent dynamic representation. The frozen encoder preserves static scene structure across observations and retains renderable, source-associated information about dynamic regions. What is missing is a mechanism that transforms these distinct source-time states into the state requested at $t^*$. AnySpaceTime therefore keeps the source-anchored spatial tokens and predicts a residual for each source observation, as defined in Eq.~\ref{eq:ast_factorization}. The target time controls this latent update, after which the target camera controls rendering. This separation uses the spatial structure already present in the pretrained model while learning the temporal reconciliation that the frozen static model lacks.

Importantly, the parameterization does \emph{not} impose a hard zero-update constraint when the source and target times coincide. Static scenes and time-aligned references are handled by the same model, and small temporal updates are an empirical behavior rather than a structural guarantee. In this paper, the ``zero-motion case'' refers to the task condition in which all observations share a common scene state, rather than to a parameterization constraint that enforces an exactly zero latent residual.

\subsection{Coefficient Magnitudes versus Actual Latent Updates}
\label{app:nav:6}
\label{app:coeff_vs_residual}

For token $n$ in reference observation $s$, let $\mathbf a_{s,n}(t^*)\in\mathbb{R}^{1\times K}$ be its coefficient row vector at target time $t^*$. The modeled residual is
\begin{equation}
\Delta \mathbf z_{\mathrm{spa},s,n}(t^*)
=
g\,\mathbf a_{s,n}(t^*)\mathbf B,
\end{equation}
where $\mathbf B\in\mathbb{R}^{K\times d}$ contains the motion bases and $g$ is the learnable scalar gain. The squared residual norm depends on both the coefficients and the inner products between basis directions:
\begin{equation}
\left\|
\Delta \mathbf z_{\mathrm{spa},s,n}(t^*)
\right\|_2^2
=
g^2\,
\mathbf a_{s,n}(t^*)
\mathbf B\mathbf B^\top
\mathbf a_{s,n}(t^*)^\top.
\end{equation}
The matrix $\mathbf B\mathbf B^\top$ contains the pairwise inner products of the motion bases. Thus, the coefficient maps in Fig.~5 show where individual basis directions are activated; update strength depends on their combined contribution through $\mathbf a_{s,n}(t^*)\mathbf B$. A single coefficient magnitude is not a direct measure of the residual norm.

\subsection{Notation Clarification}
\label{app:nav:7}
\label{app:notation}

Throughout the supplement, $S$ is the number of reference observations, $N$ is the number of spatial tokens per observation, $d$ is their feature dimension, and $K$ is the number of motion bases. We use $\mathbf z_{\mathrm{spa}}$ for spatial tokens, $\mathbf A_s(t^*)\in\mathbb{R}^{N\times K}$ for the coefficient matrix associated with reference observation $s$, and $\mathbf B\in\mathbb{R}^{K\times d}$ for the motion-basis matrix. The default configuration uses $K=24$. We denote the training loss weights by $\lambda_{\mathrm{MSE}}$, $\lambda_{\mathrm{LPIPS}}$, and $\lambda_{\mathrm{ortho}}$.

\section{Selecting Intermediate Features for Motion Modeling}
\label{app:nav:8}
\label{app:motion-features}

The motion branch reads intermediate activations from the frozen spatial encoder. We therefore examine whether these features retain information about scene dynamics and which encoder depths provide useful motion cues. Experiments are conducted on Dynamic Replica using the pretrained 24-layer LagerNVS encoder, which remains frozen throughout the analysis. Let
\[
Z_{s,n}^{(\ell)} \in \mathbb{R}^{D}
\]
denote the intermediate token at encoder layer $\ell$ and patch-grid location $n$ for observation $s$, where $D=2048$.

\paragraph{Raw feature variation.}
We first test whether temporal changes in the frozen features correlate with dynamic image regions. For two temporally separated observations $s$ and $s'$, we normalize the token features along the channel dimension,
\begin{equation}
\widetilde Z_{s,n}^{(\ell)}
=
\frac{Z_{s,n}^{(\ell)}}{\|Z_{s,n}^{(\ell)}\|_2},
\end{equation}
and measure the variation magnitude
\begin{equation}
d_{s,s',n}^{(\ell)}
=
\left\|
\widetilde Z_{s',n}^{(\ell)}
-
\widetilde Z_{s,n}^{(\ell)}
\right\|_2 .
\end{equation}
We evaluate the alignment of $d^{(\ell)}$ with dynamic regions using the dynamic/static ratio, average precision (AP), correlation with the dynamic mask, and Top-20\% overlap. Across temporal strides of 5, 8, and 10, dynamic regions consistently exhibit larger feature changes than static regions, with dynamic/static ratios of approximately $1.82$--$2.00$. Direct localization using the scalar variation magnitude is strongest in shallow layers: L2 achieves the highest AP ($0.664$), while L1 gives the highest correlation ($0.575$) and Top-20\% overlap ($0.658$). This ordering is consistent across the three temporal strides.

\paragraph{Linear motion probes.}
The scalar magnitude $d^{(\ell)}$ captures how strongly a token changes, but discards the channel-wise structure of that change. We therefore retain
\begin{equation}
v_{s,s',n}^{(\ell)}
=
\left|
\widetilde Z_{s',n}^{(\ell)}
-
\widetilde Z_{s,n}^{(\ell)}
\right|
\in \mathbb{R}^{D}
\end{equation}
where $|\cdot|$ is applied elementwise, so $v_{s,s',n}^{(\ell)}$ retains one absolute difference per feature channel. We train lightweight linear probes on these vectors while keeping the encoder fixed. We consider two complementary targets. The \textbf{dynamic-region probe} predicts whether a patch belongs to a dynamic region, while the \textbf{motion-magnitude probe} regresses the displacement magnitude of visible Dynamic Replica trajectories. For multi-layer probes, features from several encoder depths are concatenated along the channel dimension. The probe consists of a normalization layer followed by a linear prediction head.

Table~\ref{tab:B1} reports the main results on the larger 48/16 sequence split. In contrast to raw variation magnitude, supervised readout favors intermediate layers. L12 gives the highest single-layer AP for dynamic-region classification ($0.847$), while L16 gives the lowest single-layer trajectory RMSE ($0.170$) and highest correlation ($0.557$). Combining multiple depths provides a further improvement: L8+12+16 reaches an AP of $0.885$, while L12+16+24 improves trajectory correlation to $0.704$ with an RMSE of $0.146$.

\begin{table}[t]
\centering
\small
\setlength{\tabcolsep}{7pt}
\caption{Linear probing of frozen intermediate features. AP evaluates dynamic-region prediction; RMSE and Pearson correlation evaluate motion-magnitude regression. The encoder is frozen for all probes.}
\label{tab:B1}
\begin{tabular}{lccc}
\toprule
Encoder features & Dynamic AP $\uparrow$ & Motion RMSE $\downarrow$ & Motion Corr. $\uparrow$ \\
\midrule
L1                & 0.806          & 0.193          & 0.394          \\
L4                & 0.809          & 0.189          & 0.403          \\
L8                & 0.812          & 0.181          & 0.477          \\
\textbf{L12}      & \textbf{0.847} & 0.173          & 0.538          \\
L14               & 0.843          & 0.172          & 0.550          \\
\textbf{L16}      & 0.829          & \textbf{0.170} & \textbf{0.557} \\
L20               & 0.791          & 0.173          & 0.536          \\
L24               & 0.793          & 0.175          & 0.532          \\
L12+16            & 0.880          & 0.151          & 0.671          \\
\textbf{L8+12+16} & \textbf{0.885} & 0.150          & 0.677          \\
L12+16+24         & 0.882          & \textbf{0.146} & \textbf{0.704} \\
\bottomrule
\end{tabular}
\end{table}

The two analyses reveal complementary behavior across encoder depth. Shallow layers are most sensitive to direct local appearance changes, whereas motion-related information becomes more linearly accessible in intermediate layers. Multi-layer probes further indicate that different depths contain complementary cues; in particular, L24 is not the strongest layer in isolation, but improves motion-magnitude prediction when combined with L12 and L16.

These observations motivate using intermediate frozen encoder features as inputs to the motion branch rather than relying only on the final encoder representation. We use the probing results as evidence that such intermediate features contain accessible motion cues and to guide feature selection. Importantly, the probes measure representation quality rather than downstream rendering quality; they do not by themselves establish that a particular layer combination is optimal for final novel-view synthesis.

\section{Empirical Structure and Rank of Latent Temporal Updates}
\label{app:nav:9}
\label{app:rank}

\paragraph{Matched token residuals.}
We examine temporal differences in the frozen LagerNVS token space before imposing the factorization used by AnySpaceTime. The selected camera poses are exactly fixed across the two times for all ten cases: $\operatorname{Pose}(t_i,v_j)=\operatorname{Pose}(t_k,v_j)$. Each view therefore receives the same camera token at both times. For object patches, pixel-level Face-ID flow maps the patch centroid to the same object face at the other time; for background patches, mutual depth and camera reprojection with an occlusion and depth check establishes correspondence. Boundary and low-purity object patches are excluded. For matched object tokens, the measured residual is
\begin{equation}
    \mathbf{r}_{j,p}=\mathbf{f}(t_k,v_j,p')-\mathbf{f}(t_i,v_j,p)\in\mathbb{R}^{768},
    \label{eq:app_measured_residual}
\end{equation}
where $p'$ is the Face-ID-flow match of patch $p$. Background residuals use the verified same-pixel correspondence permitted by the fixed camera poses.

We use two encoding protocols. Type~1 jointly encodes all eight observations $[A_1,A_2,A_3,A_4,B_1,B_2,B_3,B_4]$ and compares tokens at fixed view IDs across the two times. Type~2 separately encodes $[A_1,A_2,A_3,A_4]$ and $[A_1,B_2,B_3,B_4]$, then compares the corresponding tokens from views 2--4. The second protocol also exposes a context effect: although $A_1$ is identical in both inputs, changing its companion observations changes its output tokens. Its median background and object angular changes are $0.021$ and $0.059$ radians, respectively. Thus the measured residuals include effects of joint attention as well as scene evolution; they are not a direct ground truth for a pure physical motion field.

\paragraph{Energy concentration.}
For each protocol and case, we stack the matched residuals as rows of a matrix and compute its singular values $\sigma_1\geq\cdots\geq\sigma_m\geq0$, where $m$ is the number of singular values. We summarize the spectrum by
\begin{equation}
E(k)=\frac{\sum_{i=1}^{k}\sigma_i^2}{\sum_{i=1}^{m}\sigma_i^2},
\qquad
R_{90}=\min\bigl\{k\in\{1,\ldots,m\}:E(k)\geq0.9\bigr\}.
\end{equation}
Here $E(k)$ is the fraction of residual energy captured by the first $k$ singular directions, and $R_{90}$ is the smallest number of directions needed to capture at least 90\% of that energy. The SVD is computed separately for object and background regions within each protocol-case, with at most 512 sampled residuals per group; Table~\ref{tab:app_pilot_rank} aggregates the ten case-level results by median. It is not an SVD over all residuals pooled across scenes.

\begin{table}[!htp]
\centering
\small
\setlength{\tabcolsep}{5pt}
\caption{Matched-token residual spectra in the 10-case fixed-camera Syn4D pilot. Entries are medians across cases. Coordinate $R_{90}$ sorts the original feature coordinates by residual energy, rather than using SVD directions.}
\label{tab:app_pilot_rank}
\begin{tabular}{llcccc}
\toprule
Protocol & Region & SVD $R_{90}$ $\downarrow$ & $E(16)$ $\uparrow$ & $E(32)$ $\uparrow$ & Coordinate $R_{90}$ $\downarrow$ \\
\midrule
Type 1: joint encoding & Background & 17.0 & 89.6\% & -- & 549.5 \\
                       & Object     & 32.5 & 81.2\% & 90.1\% & 577.5 \\
Type 2: reference split & Background & 19.5 & 88.2\% & -- & 546.5 \\
                        & Object     & 32.0 & 81.5\% & 90.4\% & 569.5 \\
\bottomrule
\end{tabular}
\end{table}

Across both protocols, approximately 32 SVD directions capture 90\% of the object-residual energy in a 768-dimensional token space. The object $R_{90}$ values range from 18 to 37 across the 20 protocol-case results, and every result has $R_{90}\leq40$. By contrast, ranking the original feature coordinates by energy requires approximately 570 coordinates to reach the same threshold. The temporal residuals are therefore concentrated in a low-dimensional \emph{directional} subspace within each case, rather than in a small fixed subset of feature channels. This provides empirical motivation for representing updates as weighted combinations of learned basis directions. The higher object $R_{90}$ and lower $E(16)$ relative to background also indicate that dynamic regions require more directions than background changes.

The pilot supports a case-local, fixed-camera statement. Each case contains one temporal pair, so the spectra do not establish that one basis spans multiple target times or that a basis is shared across scenes. The default AnySpaceTime model uses $K=24$ motion bases, but the pilot reports $E(16)$ and $E(32)$ rather than $E(24)$; it therefore does not establish the energy captured by 24 measured-token directions. The basis count is evaluated through downstream rendering ablations. The measured tokens are 768-dimensional; the following model analysis uses the spatial-token dimension $d$ and does not assume that the two token spaces are identical.

\paragraph{Rank of the modeled update.}
For a fixed reference set, stack the coefficient matrices for all $S$ observations at target time $t^*$ as
\[
\mathbf{A}(t^*)
=
\begin{bmatrix}
\mathbf{A}_1(t^*)\\
\vdots\\
\mathbf{A}_S(t^*)
\end{bmatrix}
\in\mathbb{R}^{SN\times K}.
\]
The context-dependent basis matrix $\mathbf{B}\in\mathbb{R}^{K\times d}$ is shared across these observations. Likewise, let $\Delta\mathbf{Z}_{\mathrm{spa}}(t^*)\in\mathbb{R}^{SN\times d}$ denote the spatial-token residuals stacked over all reference observations. Equation~\ref{eq:ast_factorization} then gives
\begin{equation}
\Delta\mathbf{Z}_{\mathrm{spa}}(t^*)
=
g\,\mathbf{A}(t^*)\mathbf{B},
\label{eq:app_matrix_update}
\end{equation}
and therefore
\begin{equation}
\operatorname{rank}\!\left(
\Delta\mathbf{Z}_{\mathrm{spa}}(t^*)
\right)
\leq
\min\!\left\{
\operatorname{rank}(\mathbf{A}(t^*)),
\operatorname{rank}(\mathbf{B})
\right\}
\leq K.
\label{eq:app_rank_bound}
\end{equation}
The same $\mathbf{B}$ is reused for every target time queried from this reference set. Stacking the modeled residual matrices for several target times along the token dimension therefore also yields rank at most $K$. This bound describes the parameterization; the independently measured spectra above provide empirical motivation for using a compact basis.

\section{Implementation Details and Additional Evaluations}
\label{app:nav:10}
\label{app:details}

\subsection{Architecture and Optimization}
\label{app:nav:11}

AnySpaceTime initializes its spatial encoder and renderer from LagerNVS. The spatial encoder remains frozen. Selected intermediate encoder tokens are augmented with source-ray and timestamp embeddings, then processed by the motion encoder, which alternates attention within and across reference observations. The motion-basis decoder aggregates these motion tokens with $K=24$ learned queries and row-normalizes the resulting bases. For each target time, the coefficient decoder combines each source token with its ray, patch position, target time, and source-to-target time offset. Its coefficients form the residual in Eq.~\ref{eq:ast_factorization}; the adapted spatial tokens are then passed to the LoRA-adapted renderer with the target camera. Spatial tokens, motion tokens, and bases are computed once per reference set and reused across target queries, while target-time coefficients and rendering are query dependent.

At each token location, we represent the reference ray by its 6D Pl\"ucker coordinates $(\mathbf{d},\mathbf{o}\times\mathbf{d})$, where $\mathbf{o}$ is the camera center and $\mathbf{d}$ is the unit ray direction, and project these coordinates into a token embedding.

\paragraph{Target-sampling clarification.}
Each training example uses eight target timestamps: four coincide with the reference timestamps, and four are distinct from them. At each target timestamp, we sample eight target images for supervision, giving $8 \times 8 = 64$ target-image samples per training example. For Ego-Exo4D, the four available fixed camera views are each sampled twice at every target timestamp, e.g., in the order $(0,1,2,3,0,1,2,3)$, where each index identifies a camera. Thus, the eight samples at a given timestamp contain four distinct camera views, each repeated twice. The 16--48 range reported for reference sampling specifies the temporal span of the reference window in frames, rather than the number of target timestamps or images.

The motion branch and renderer LoRA parameters are trained jointly with AdamW for 16,000 iterations using $512\times512$ images and eight reference observations per example. The global batch size is 16. Training examples are sampled from five reference-observation patterns: fixed-view temporal sequences (20\%), fixed-time multi-view captures (10\%), monocular moving-camera trajectories with coupled changes in time and viewpoint (50\%), synchronized multi-view sequences (10\%), and asynchronous multi-view observations (10\%). The renderer LoRA rank is eight. Training uses target RGB supervision with MSE, LPIPS, and basis orthogonality regularization as specified in the main paper; no depth, optical flow, scene flow, or 3D trajectory labels are used. Table~\ref{tab:app_training} summarizes the architecture and optimization settings.

\begin{table}[ht]
\centering
\caption{Architecture and optimization configuration. The reference-sampling ranges apply to SynCamVideo, Ego-Exo4D, and the room- and table-scale subsets of ACE-Data-0.}
\label{tab:app_training}
\small
\begin{tabular}{@{}p{0.43\linewidth}p{0.48\linewidth}@{}}
\toprule
Setting & Value \\
\midrule
Spatial initialization & LagerNVS \\
Trainable parameters & Motion branch and renderer LoRA \\
Optimizer & AdamW \\
Training iterations & 16,000 \\
Image resolution & $512\times512$ \\
Reference observations per example & 8 \\
Motion bases $K$ & 24 \\
Renderer LoRA rank & 8 \\
Motion branch learning rate & $5\times10^{-5}$; 500-step warmup, then cosine decay to $10^{-5}$ \\
Renderer LoRA learning rate & $10^{-6}$ \\
Batch size & 2 per step; global batch 16 ($2\times8$) \\
$\lambda_{\mathrm{MSE}},\lambda_{\mathrm{LPIPS}},\lambda_{\mathrm{ortho}}$ & $1.0,\ 0.5,\ 0.01$ \\
Selected encoder layers & 12, 16, and 24 \\
Motion encoder/decoder depths & 3 / 2 layers \\
Attention heads & 12 \\
Reference sampling & Random; 16--48-frame temporal span and 2--8-frame gap between adjacent timestamps \\
Target timestamps & 8: four coincide with reference times, four do not \\
\bottomrule
\end{tabular}
\end{table}

\subsection{Evaluation Protocol}
\label{app:nav:12}
\label{app:evaluation_protocol}

This section describes camera handling and evaluation sampling, followed by additional results. Tables~\ref{tab:seen_unseen_dynamic} and~\ref{tab:app_continuous_monocular} cover monocular inputs, and Table~\ref{tab:app_dynamic_regions} separates dynamic-region and background performance. The multi-view protocols accompany Tables~\ref{tab:multiview_dynamic} and~\ref{tab:app_async_seen_unseen}.

\paragraph{Shared evaluation setup.}
Each reference observation is $(I_s,t_s,\Pi_s)$, and each held-out target is $(I^*,t^*,\Pi^*)$, where $I^*$ is the ground-truth RGB image. Target RGB images are excluded from the reference set. We use the same model without task-specific finetuning. Within each benchmark, methods share target queries, output resolution, and metric implementations.

\paragraph{Benchmarks and input patterns.}
The main quantitative evaluations cover novel-view synthesis at observed and unobserved timestamps on Neural 3D Video~\citep{li2022neural3dvideo}, Immersive~\citep{broxton2020immersive}, and PKU-DyMVHumans~\citep{zheng2024PKU-DyMVHumans}; synchronized and asynchronous multi-view dynamic NVS on Neural 3D Video; and static multi-view NVS on RealEstate10K~\citep{zhou2018stereomagnification}, DL3DV-10K~\citep{ling2024dl3dv}, and ACID~\citep{liu2021infinitenature}. Static observations share one scene time. Synchronized multi-view observations share timestamps across cameras, whereas asynchronous observations may be captured at distinct times. We report PSNR, SSIM, and LPIPS; the sampling and aggregation rules are detailed below.

\paragraph{Camera alignment and normalization.}
NoPo4D and NeoVerse-Reconstructor reconstruct the scene and predict camera poses from all context frames without ground-truth pose input. For evaluation, we estimate a single global Sim(3) transform from ground-truth to predicted coordinates using all context camera poses, and apply it to every target camera while keeping the reconstructed scene unchanged. No per-target or per-time alignment is performed.

C4G receives ground-truth context poses, with camera coordinates normalized using the context baseline and the first reference camera. Target poses specify the query viewpoints, and target RGB images are used only to compute evaluation metrics.

\paragraph{Monocular-video evaluation.}
The reference sequences on Neural 3D Video, Immersive, and PKU-DyMVHumans are constructed by sampling across camera positions in a multi-camera array, with one image retained at each reference timestamp. This produces monocular-video observations with changing time and viewpoint, but the sampled camera positions need not form a continuous trajectory.

For Table~\ref{tab:monocular_dynamic}, each example uses eight reference observations, with one camera sampled at each of eight timestamps. The \textbf{observed-time} targets comprise the full grid of eight held-out cameras at these same timestamps, yielding 64 queries. The \textbf{unobserved-time} targets use the same eight held-out cameras at seven timestamps not present in the reference set but lying within the reference interval, yielding 56 queries. Both groups use the same reference images and sampling windows.

Within each group, metrics are averaged over queries within each example, then over sampling windows within each scene, and finally equally across scenes. For each metric $M$, Table~\ref{tab:monocular_dynamic} reports
\begin{equation}
M_{\mathrm{overall}}=\tfrac{1}{2}\left(M_{\mathrm{seen}}+M_{\mathrm{unseen}}\right),
\end{equation}
where $M_{\mathrm{seen}}$ and $M_{\mathrm{unseen}}$ are the group-level averages defined above. This gives the two temporal groups equal weight despite their different query counts. Table~\ref{tab:seen_unseen_dynamic} reports the groups separately.

Two Immersive windows with degenerate context-camera alignment are excluded from the common evaluation set for all methods; failed evaluations are not assigned zero scores. To keep the comparison focused on feed-forward reconstruction, C4G is evaluated without VDM, and NeoVerse uses its reconstruction-only output without refinement. These are the configurations used throughout the monocular-video comparison.

\begin{table}[!htbp]
  \centering
  \caption{Separate results at observed and unobserved target times using the same reference images, held-out cameras, and sampling windows. Each window contains 64 observed-time queries and 56 unobserved-time queries.}
  \label{tab:seen_unseen_dynamic}
  \footnotesize
  \setlength{\tabcolsep}{2pt}
  \begin{tabular*}{\textwidth}{@{\extracolsep{\fill}}l ccc ccc ccc@{}}
    \toprule
    & \multicolumn{3}{c}{Neural 3D Video}
    & \multicolumn{3}{c}{Immersive}
    & \multicolumn{3}{c}{PKU-DyMVHumans} \\
    \cmidrule(lr){2-4}\cmidrule(lr){5-7}\cmidrule(lr){8-10}
    Method & PSNR$\uparrow$ & SSIM$\uparrow$ & LPIPS$\downarrow$
    & PSNR$\uparrow$ & SSIM$\uparrow$ & LPIPS$\downarrow$
    & PSNR$\uparrow$ & SSIM$\uparrow$ & LPIPS$\downarrow$ \\
    \midrule
    \multicolumn{10}{c}{Observed target times (seen-time)} \\
    \midrule
    4DGT & 12.24 & 0.414 & 0.550 & 11.20 & 0.347 & 0.624 & 17.30 & \underline{0.714} & 0.373 \\
    C4G (w/o VDM) & 14.55 & 0.465 & 0.554 & \underline{14.09} & \underline{0.505} & 0.772 & 16.71 & 0.529 & 0.406 \\
    MoVieS & \underline{18.10} & \underline{0.652} & \underline{0.211} & 13.46 & 0.435 & \underline{0.439} & \underline{20.57} & 0.571 & \underline{0.209} \\
    NeoVerse (w/o refinement) & 11.43 & 0.322 & 0.547 & 10.02 & 0.185 & 0.799 & 16.38 & 0.627 & 0.452 \\
    NoPo4D & 13.19 & 0.508 & 0.339 & 7.50 & 0.399 & 0.659 & 10.41 & 0.447 & 0.528 \\
    \midrule
    \textbf{AnySpaceTime} & \textbf{22.03} & \textbf{0.707} & \textbf{0.154} & \textbf{20.43} & \textbf{0.623} & \textbf{0.311} & \textbf{22.92} & \textbf{0.842} & \textbf{0.139} \\
    \midrule
    \multicolumn{10}{c}{Unobserved target times (unseen-time)} \\
    \midrule
    4DGT & 12.35 & 0.416 & 0.549 & 11.22 & 0.349 & 0.622 & 17.33 & \underline{0.715} & 0.373 \\
    C4G (w/o VDM) & 14.55 & 0.465 & 0.553 & \underline{14.08} & \underline{0.505} & 0.772 & 16.72 & 0.533 & 0.406 \\
    MoVieS & \underline{18.14} & \underline{0.653} & \underline{0.210} & 13.46 & 0.436 & \underline{0.438} & \underline{20.52} & 0.572 & \underline{0.211} \\
    NeoVerse (w/o refinement) & 13.37 & 0.398 & 0.498 & 10.95 & 0.282 & 0.744 & 15.95 & 0.604 & 0.470 \\
    NoPo4D & 13.20 & 0.509 & 0.339 & 7.52 & 0.400 & 0.657 & 10.40 & 0.449 & 0.529 \\
    \midrule
    \textbf{AnySpaceTime} & \textbf{22.04} & \textbf{0.707} & \textbf{0.155} & \textbf{20.42} & \textbf{0.622} & \textbf{0.311} & \textbf{22.93} & \textbf{0.842} & \textbf{0.140} \\
    \bottomrule
  \end{tabular*}
\end{table}

\begingroup
\paragraph{Novel-view synthesis from monocular observations.}
On DyCheck, Nerfies, and HyperNeRF, we sample 13 reference frames from a single moving camera and query synchronized held-out views at the reference timestamps. For the NVIDIA Dynamic Scene benchmark, we use 12 references selected by round-robin sampling across cameras and times~\citep{btimer}. Target images are held out from the references. We evaluate the feed-forward methods and the static LagerNVS backbone without fine-tuning. The per-scene baselines are fitted to the same dataset-specific reference observations.

\begin{table}[!htbp]
\centering
\small
\caption{\textbf{Novel-view synthesis from monocular observations.} PSNR ($\uparrow$, dB). Best results are bold.}
\label{tab:app_monocular_heldout_views}
\begin{tabular}{@{}lcccc@{}}
\toprule
Method & DyCheck & Nerfies & HyperNeRF & NVIDIA \\
\midrule
\multicolumn{5}{@{}l}{\emph{Feed-forward baselines}} \\
4DGT~\citep{xu2025fourDGT} & 10.38 & 16.16 & 13.57 & 15.03 \\
MoVieS~\citep{lin2026movies} & 11.33 & 16.94 & \textbf{16.64} & \textbf{17.34} \\
C4G (w/o VDM)~\citep{kim2026c4g} & 12.74 & 16.13 & 14.47 & 13.82 \\
NeoVerse (w/o refinement)~\citep{yang2026neoverse} & 8.19 & 12.57 & 11.02 & 11.91 \\
LagerNVS (static)~\citep{szymanowicz2026lagernvs} & 14.93 & 18.15 & 15.18 & 16.58 \\
\midrule
\multicolumn{5}{@{}l}{\emph{Per-scene optimization baselines}} \\
4DGS~\citep{4dgs} & 11.29 & 16.04 & 16.10 & 15.03 \\
Shape of Motion~\citep{shapeofmotion} & 12.12 & 15.64 & 16.21 & 16.09 \\
\midrule
AnySpaceTime & \textbf{15.69} & \textbf{20.03} & 15.84 & 17.25 \\
\bottomrule
\end{tabular}
\end{table}

Table~\ref{tab:app_monocular_heldout_views} shows that AnySpaceTime improves over the unadapted LagerNVS backbone on all four benchmarks and obtains the highest PSNR on DyCheck and Nerfies. MoVieS obtains the highest PSNR on HyperNeRF and NVIDIA.
\par
\endgroup

\paragraph{Interpolation along continuous monocular camera trajectories.}
We additionally evaluate interpolation from monocular dynamic inputs on DAVIS~\citep{perazzi2016davis}, Dynamic-RE10K~\citep{chen2026wildrayzer}, and DynPose~\citep{rockwell2025dynpose}, sampling 30 scenes from each dataset. Here, reference images follow a continuous camera trajectory within a monocular video, and targets are held-out frames at intermediate timestamps along the same trajectory. This setting evaluates interpolation with coupled changes in scene time and camera viewpoint, complementing the cross-camera sampling protocol above. Table~\ref{tab:app_continuous_monocular} reports the results using C4G without VDM refinement and the reconstruction-only output of NeoVerse. AnySpaceTime achieves the best reported PSNR, SSIM, and LPIPS on all three datasets. Its PSNR exceeds the next-best method, MoVieS, by 2.18, 2.65, and 3.81\,dB on DAVIS, Dynamic-RE10K, and DynPose, respectively.

\par\addvspace{10pt}
\noindent\begin{minipage}{\linewidth}
\captionsetup{type=table}
  \centering
  \caption{\textbf{Interpolation along continuous camera trajectories with monocular dynamic inputs.}
  Results on DAVIS, Dynamic-RE10K, and DynPose.
  \textsuperscript{\ding{72}} denotes C4G without VDM, and \textsuperscript{\ding{73}} denotes NeoVerse without refinement.
  The best and second-best results are highlighted in bold and underlined, respectively.}
  \label{tab:app_continuous_monocular}
  \footnotesize
  \setlength{\tabcolsep}{2pt}
  \begin{tabular*}{\textwidth}{@{\extracolsep{\fill}}l ccc ccc ccc@{}}
    \toprule
    & \multicolumn{3}{c}{DAVIS}
    & \multicolumn{3}{c}{Dynamic-RE10K}
    & \multicolumn{3}{c}{DynPose} \\
    \cmidrule(lr){2-4}\cmidrule(lr){5-7}\cmidrule(lr){8-10}
    Method & PSNR$\uparrow$ & SSIM$\uparrow$ & LPIPS$\downarrow$
    & PSNR$\uparrow$ & SSIM$\uparrow$ & LPIPS$\downarrow$
    & PSNR$\uparrow$ & SSIM$\uparrow$ & LPIPS$\downarrow$ \\
    \midrule
    C4G\textsuperscript{\ding{72}}~\citep{kim2026c4g}
      & 12.51 & 0.411 & 0.819
      & 17.14 & 0.590 & 0.390
      & 12.87 & 0.566 & 0.700 \\
    MoVieS~\citep{lin2026movies}
      & \underline{20.51} & \underline{0.646} & \underline{0.190}
      & \underline{24.03} & \underline{0.835} & \underline{0.103}
      & \underline{19.11} & \underline{0.668} & \underline{0.269} \\
    NeoVerse\textsuperscript{\ding{73}}~\citep{yang2026neoverse}
      & 13.55 & 0.316 & 0.516
      & 16.18 & 0.539 & 0.331
      & 13.94 & 0.468 & 0.619 \\
    NoPo4D~\citep{balice2026nopo4d}
      & 14.06 & 0.354 & 0.481
      & 17.33 & 0.584 & 0.257
      & 15.09 & 0.559 & 0.448 \\
    \midrule
    \textbf{AnySpaceTime}
      & \textbf{22.70} & \textbf{0.665} & \textbf{0.140}
      & \textbf{26.68} & \textbf{0.873} & \textbf{0.063}
      & \textbf{22.92} & \textbf{0.756} & \textbf{0.161} \\
    \bottomrule
  \end{tabular*}
\end{minipage}
\par\addvspace{10pt}

\paragraph{Dynamic-region evaluation.}
We further evaluate monocular interpolation separately over the full image, dynamic regions, and static background on Dynamic-RE10K~\citep{chen2026wildrayzer}. We use the same 30 clips, with one window per clip. Each window contains eight reference frames sampled at stride two and seven intervening target frames. Table~\ref{tab:app_dynamic_regions} reports the region-wise results. AnySpaceTime achieves the best dynamic-region PSNR, SSIM, and LPIPS among the compared methods. Relative to LagerNVS, dynamic-region PSNR increases from 17.85 to 20.98\,dB and LPIPS decreases from 0.275 to 0.143. On the static background, LagerNVS has higher PSNR and SSIM, while AnySpaceTime has lower LPIPS.

\begin{table}[!htbp]
\centering
\caption{\textbf{Region-wise monocular interpolation on Dynamic-RE10K.} Results are reported for the full image, dynamic regions, and static background. Best and second-best results are bold and underlined, respectively.}
\label{tab:app_dynamic_regions}
\footnotesize
\setlength{\tabcolsep}{0.8pt}
\renewcommand{\arraystretch}{1.12}
\begin{tabular*}{\textwidth}{@{\extracolsep{\fill}}l ccc ccc ccc@{}}
\toprule
& \multicolumn{3}{c}{Full image} & \multicolumn{3}{c}{Dynamic regions} & \multicolumn{3}{c}{Static background} \\
\cmidrule(lr){2-4}\cmidrule(lr){5-7}\cmidrule(lr){8-10}
Method & PSNR$\uparrow$ & SSIM$\uparrow$ & LPIPS$\downarrow$ & PSNR$\uparrow$ & SSIM$\uparrow$ & LPIPS$\downarrow$ & PSNR$\uparrow$ & SSIM$\uparrow$ & LPIPS$\downarrow$ \\
\midrule
4DGT~\citep{xu2025fourDGT} & 13.61 & 0.566 & 0.330 & 16.09 & 0.359 & 0.392 & 13.55 & 0.576 & 0.327 \\
MoVieS~\citep{lin2026movies} & 24.03 & \underline{0.834} & \underline{0.102} & \underline{18.29} & \underline{0.510} & \underline{0.216} & 24.79 & 0.849 & 0.098 \\
LagerNVS~\citep{szymanowicz2026lagernvs} & \underline{25.80} & 0.800 & 0.108 & 17.85 & 0.465 & 0.275 & \textbf{27.91} & \textbf{0.887} & \underline{0.063} \\
\midrule
\textbf{AnySpaceTime} & \textbf{26.68} & \textbf{0.872} & \textbf{0.063} & \textbf{20.98} & \textbf{0.633} & \textbf{0.143} & \underline{27.39} & \underline{0.883} & \textbf{0.059} \\
\bottomrule
\end{tabular*}
\end{table}

\paragraph{Synchronized and asynchronous multi-view evaluation.}
Table~\ref{tab:multiview_dynamic} evaluates the input patterns in Fig.~\ref{fig:unified}(c,d) on six Neural 3D Video scenes, with five windows per scene and 30 examples per setting. Each reference set contains four cameras $c_0,\ldots,c_3$ and eight images per camera, totaling 32 reference images. For a window starting at frame index $t_0$, the $k$-th reference frame from camera $c_i$ is sampled at
\[
\begin{aligned}
t_{i,k}^{\mathrm{sync}}  &= t_0+2k,\\
t_{i,k}^{\mathrm{async}} &= t_0+i+2k,
\end{aligned}
\qquad i\in\{0,\ldots,3\},\quad k\in\{0,\ldots,7\}.
\]
The asynchronous setting offsets each camera's sequence by $i$ frames while retaining a stride of two within each camera. Synchronized inputs share eight timestamps spanning $t_0$ to $t_0+14$. Asynchronous inputs occupy 18 distinct timestamps from $t_0$ to $t_0+17$, with at most two cameras observed simultaneously.

Both settings use the same camera groups, window start indices, and target queries. Targets form a grid of \textbf{eight held-out cameras at eight frame indices}, yielding \textbf{64 target images per window}. All target timestamps occur in the reference set, including in the asynchronous setting through camera $c_0$. Target-camera positions lie within the planar quadrilateral formed by the reference cameras and satisfy a calibration-based coverage filter that approximates image overlap geometrically. Each compared method uses its native inference procedure, provided camera calibration, $512\times512$ images, and the same checkpoint across both settings. For each setting separately, metrics are averaged over the 64 targets in each window, then over windows within each scene, and finally equally across scenes.

The asynchronous protocol in Table~\ref{tab:multiview_dynamic} evaluates temporally misaligned multi-view references at observed target times.

\paragraph{Temporal interpolation from asynchronous observations.}
We extend the asynchronous evaluation to target times absent from all reference observations using a separate temporal holdout schedule. We retain the same six Neural 3D Video scenes, five windows per scene, window start indices, and camera selections. Each window contains eight frames from each of four reference cameras, for a total of 32 reference images.

Let $\mathcal{T}_i$ denote the observation times of reference camera $c_i$. The two query groups satisfy
\begin{equation}
\mathcal{T}_{\mathrm{ref}}=\bigcup_{i=0}^{3}\mathcal{T}_i,
\qquad
\mathcal{T}_{\mathrm{seen}}\subseteq\mathcal{T}_{\mathrm{ref}},
\qquad
\mathcal{T}_{\mathrm{unseen}}\cap\mathcal{T}_{\mathrm{ref}}=\varnothing.
\label{eq:app_async_time_holdout}
\end{equation}
Both groups use the same reference images and eight held-out target cameras, disjoint from the reference cameras. The sampling offsets are listed below; an offset $o$ corresponds to frame $f=t_0+o$, where $t_0$ is the window start.

\par\addvspace{6pt}
\noindent\begin{minipage}{\linewidth}
\centering
\small
\setlength{\tabcolsep}{6pt}
\renewcommand{\arraystretch}{1.08}
\begin{tabular}{@{}llr@{}}
\toprule
Input/query group & Frame offsets relative to $t_0$ & Images \\
\midrule
Reference camera $c_0$ & $0,2,4,6,8,10,12,14$ & 8 \\
Reference camera $c_1$ & $1,2,5,6,9,10,13,14$ & 8 \\
Reference camera $c_2$ & $2,4,6,8,10,12,14,16$ & 8 \\
Reference camera $c_3$ & $4,5,8,9,12,13,16,17$ & 8 \\
\midrule
Seen-time targets & $0,2,4,6,8,10,12,14$ & $8\times8=64$ \\
Unseen-time targets & $3,7,11,15$ & $4\times8=32$ \\
\bottomrule
\end{tabular}
\end{minipage}
\par\addvspace{6pt}

Camera indices $c_0,\ldots,c_3$ identify the cameras selected within each window, rather than fixed dataset camera IDs. All reference and target times share the normalization $\tau=(f-t_0)/17$, preserving the actual temporal spacing across cameras. The four unseen times lie strictly within the reference interval and therefore evaluate interpolation. Seen and unseen refer to time availability; both groups query novel viewpoints.

Table~\ref{tab:app_async_seen_unseen} reports the results under this holdout schedule. AnySpaceTime achieves the highest PSNR and lowest LPIPS in both temporal groups, while MoVieS achieves the highest SSIM. AnySpaceTime obtains 22.94\,dB at seen times and 22.95\,dB at unseen times, with LPIPS of 0.116 and 0.115, respectively.

\begin{table}[!htbp]
  \centering
  \caption{\textbf{Seen- and unseen-time evaluation with asynchronous multi-view inputs on Neural 3D Video.} Both groups use the same reference inputs under the temporal holdout schedule in Eq.~\ref{eq:app_async_time_holdout}; unseen target times are absent from all reference cameras. The best and second-best results are highlighted in bold and underlined, respectively.}
  \label{tab:app_async_seen_unseen}
  \footnotesize
  \setlength{\tabcolsep}{4pt}
  \begin{tabular*}{\textwidth}{@{\extracolsep{\fill}}l ccc ccc@{}}
    \toprule
    & \multicolumn{3}{c}{Seen-time}
    & \multicolumn{3}{c}{Unseen-time} \\
    \cmidrule(lr){2-4}\cmidrule(lr){5-7}
    Method & PSNR$\uparrow$ & SSIM$\uparrow$ & LPIPS$\downarrow$
    & PSNR$\uparrow$ & SSIM$\uparrow$ & LPIPS$\downarrow$ \\
    \midrule
    4DGT~\citep{xu2025fourDGT}
      & 17.77 & 0.566 & 0.402
      & 17.76 & 0.564 & 0.401 \\
    MoVieS~\citep{lin2026movies}
      & \underline{21.77} & \textbf{0.743} & \underline{0.153}
      & \underline{21.78} & \textbf{0.744} & \underline{0.152} \\
    NoPo4D~\citep{balice2026nopo4d}
      & 17.34 & 0.536 & 0.247
      & 17.27 & 0.535 & 0.247 \\
    \midrule
    \textbf{AnySpaceTime}
      & \textbf{22.94} & \underline{0.715} & \textbf{0.116}
      & \textbf{22.95} & \underline{0.715} & \textbf{0.115} \\
    \bottomrule
  \end{tabular*}
\end{table}

\begingroup
\paragraph{Irregular camera availability.}
On Neural 3D Video, we hold out eight target cameras. At each of eight reference timestamps, we randomly sample four distinct cameras from the remaining cameras, yielding 32 reference images. Both target groups use the same reference set and held-out cameras. Seen target times coincide with reference timestamps, and unseen target times lie within the reference interval and are absent from every reference observation.

For NoPo4D~\citep{balice2026nopo4d}, we use the reference timestamps as temporal conditioning and align the calibrated target cameras to the reconstruction using the global context-based Sim(3) procedure described above. The transform is estimated from the ground-truth and predicted reference poses and then applied to the held-out target poses.

\begin{table}[!htbp]
\centering
\small
\caption{\textbf{Irregular camera availability on Neural 3D Video.} PSNR ($\uparrow$, dB) for held-out views at seen and unseen target times. Best results are bold.}
\label{tab:app_irregular_cameras}
\begin{tabular}{@{}lcc@{}}
\toprule
Method & Seen target times & Unseen target times \\
\midrule
4DGT~\citep{xu2025fourDGT} & 16.50 & 16.52 \\
MoVieS~\citep{lin2026movies} & 22.10 & 22.03 \\
NoPo4D~\citep{balice2026nopo4d} & 16.82 & 16.58 \\
\midrule
AnySpaceTime (Monocular-only) & 23.14 & 23.10 \\
AnySpaceTime (Unified) & \textbf{23.98} & \textbf{23.91} \\
\bottomrule
\end{tabular}
\end{table}

AnySpaceTime achieves the highest PSNR in both groups in Table~\ref{tab:app_irregular_cameras}. The unified model's PSNR decreases by $0.07$\,dB from seen to unseen target times under this sampling protocol.
\par
\endgroup

\paragraph{Scope of bullet-time evaluation.}
We use ``bullet-time'' for queries with a fixed target time and varying viewpoints. Figure~6 of the main paper evaluates this setting qualitatively; no separate bullet-time benchmark or metric is used.

\begin{table}[!htbp]
\centering
\small
\caption{\textbf{Sensitivity to reference-camera pose errors on Neural 3D Video.} We perturb reference-camera rotations and positions independently with zero-mean Gaussian noise and keep target poses at ground truth. Synthetic noise levels are paired RMS magnitudes, with translation expressed relative to the scene camera scale. We also evaluate reference poses estimated by ViPE~\citep{huang2025vipe}.}
\label{tab:app_pose_noise}
\begin{tabular}{@{}lccc@{}}
\toprule
Reference pose setting & PSNR$\uparrow$ & SSIM$\uparrow$ & LPIPS$\downarrow$ \\
\midrule
Ground truth & \textbf{28.88} & \textbf{0.886} & \textbf{0.054} \\
GT + noise ($1^\circ$ / $1\%$) & 25.25 & 0.780 & 0.087 \\
GT + noise ($3^\circ$ / $3\%$) & 20.38 & 0.608 & 0.223 \\
GT + noise ($5^\circ$ / $5\%$) & 18.85 & 0.566 & 0.327 \\
ViPE-estimated poses & 24.42 & 0.724 & 0.102 \\
\bottomrule
\end{tabular}
\end{table}

\subsection{Ablation Studies and Sampling Sensitivity}
\label{app:nav:13}

We examine reference sampling in Tables~\ref{tab:app_context_length} and~\ref{tab:app_time_stride}, and model components and motion-basis capacity in Tables~\ref{tab:app_component_ablation} and~\ref{tab:app_basis_capacity}.

\begingroup
\paragraph{Matched training data and observation sampling.}
We train AnySpaceTime and 4DGT on Ego-Exo4D~\citep{grauman2024egoexo4d} using matched training data and observation sampling, and evaluate on Neural 3D Video under monocular, synchronized multi-view, and asynchronous multi-view inputs. We train two 4DGT variants, with and without depth and normal supervision. Table~\ref{tab:app_matched_4dgt} reports higher PSNR for AnySpaceTime across all three settings.

\begin{table}[!htbp]
\centering
\small
\caption{\textbf{Matched training-data and sampling comparison on Neural 3D Video.} PSNR ($\uparrow$, dB). Best results are bold.}
\label{tab:app_matched_4dgt}
\begin{tabular}{@{}lccc@{}}
\toprule
Method & Monocular & Sync. multi-view & Async. multi-view \\
\midrule
4DGT (w/o depth and normals) & 9.23 & 13.33 & 14.23 \\
4DGT (w/ depth and normals) & 11.82 & 17.23 & 16.35 \\
AnySpaceTime & \textbf{19.45} & \textbf{20.25} & \textbf{19.80} \\
\bottomrule
\end{tabular}
\end{table}

\paragraph{Reference count on Neural 3D Video.}
We evaluate monocular inputs with 8, 16, 32, or 64 references. Each method uses the same checkpoint across counts without fine-tuning. Both AnySpaceTime variants were trained with eight references. The monocular-only variant uses only the monocular observation pattern during temporal adaptation, and the unified variant uses mixed observation patterns.

\begin{table}[!htbp]
\centering
\small
\caption{\textbf{Reference-count sensitivity on Neural 3D Video.} PSNR ($\uparrow$, dB). Best results are bold.}
\label{tab:app_n3dv_reference_count}
\begin{tabular}{@{}lcccc@{}}
\toprule
Method & 8 refs. & 16 refs. & 32 refs. & 64 refs. \\
\midrule
4DGT~\citep{xu2025fourDGT} & 12.30 & 16.43 & 16.58 & 16.09 \\
MoVieS~\citep{lin2026movies} & 18.12 & 17.94 & 18.20 & 18.25 \\
NoPo4D~\citep{balice2026nopo4d} & 13.20 & 13.45 & 14.08 & 14.33 \\
\midrule
AnySpaceTime (Monocular-only) & 21.33 & 20.21 & 19.82 & 19.38 \\
AnySpaceTime (Unified) & \textbf{22.04} & \textbf{20.94} & \textbf{20.58} & \textbf{20.15} \\
\bottomrule
\end{tabular}
\end{table}

Both AnySpaceTime variants achieve higher PSNR than the baselines at each tested count in Table~\ref{tab:app_n3dv_reference_count}. The unified model's PSNR decreases from $22.04$ to $20.15$\,dB as the reference count increases from 8 to 64.
\par
\endgroup

We additionally evaluate monocular dynamic-camera interpolation on DynPose-100K~\citep{rockwell2025dynpose}, Neural3DV~\citep{li2022neural3dvideo}, and Immersive~\citep{broxton2020immersive}. Here $C$ and $T$ denote the numbers of reference and target images, respectively; stride is the frame-index gap between reference observations.

Table~\ref{tab:app_context_length} varies $C$ on DynPose-100K while holding $T=3$ and stride at two. Increasing $C$ also widens the reference time interval, so this experiment measures the combined effect of reference count and temporal coverage. Table~\ref{tab:app_time_stride} separately varies stride on Neural3DV and Immersive while holding $C=T=8$.

\begin{table}[!htbp]
\centering
\caption{\textbf{Reference-set size on DynPose-100K.} All settings use the same three target frames and stride two. Increasing $C$ also expands temporal coverage. Best results are bold; second-best results are underlined.}
\label{tab:app_context_length}
\footnotesize
\setlength{\tabcolsep}{2pt}
\renewcommand{\arraystretch}{1.12}
\begin{tabular*}{\textwidth}{@{\extracolsep{\fill}}l ccc ccc ccc@{}}
\toprule
& \multicolumn{3}{c}{$C=4$} & \multicolumn{3}{c}{$C=16$} & \multicolumn{3}{c}{$C=32$} \\
\cmidrule(lr){2-4}\cmidrule(lr){5-7}\cmidrule(lr){8-10}
Method & PSNR$\uparrow$ & SSIM$\uparrow$ & LPIPS$\downarrow$ & PSNR$\uparrow$ & SSIM$\uparrow$ & LPIPS$\downarrow$ & PSNR$\uparrow$ & SSIM$\uparrow$ & LPIPS$\downarrow$ \\
\midrule
4DGT~\citep{xu2025fourDGT} & 13.76 & 0.581 & 0.561 & 16.77 & 0.642 & 0.547 & 15.67 & \underline{0.626} & 0.571 \\
MoVieS~\citep{lin2026movies} & \underline{20.10} & \underline{0.685} & \underline{0.227} & \underline{18.55} & \underline{0.660} & \underline{0.297} & \underline{17.18} & 0.621 & \underline{0.358} \\
NoPo4D~\citep{balice2026nopo4d} & 14.84 & 0.548 & 0.464 & 15.25 & 0.553 & 0.444 & 15.53 & 0.558 & 0.454 \\
\midrule
\textbf{AnySpaceTime} & \textbf{23.13} & \textbf{0.761} & \textbf{0.159} & \textbf{22.65} & \textbf{0.737} & \textbf{0.173} & \textbf{21.60} & \textbf{0.723} & \textbf{0.212} \\
\bottomrule
\end{tabular*}
\end{table}

AnySpaceTime achieves the highest PSNR and SSIM and the lowest LPIPS at every reference-set size. With the same three target frames, its PSNR decreases from 23.13 to 21.60\,dB as $C$ increases from 4 to 32. MoVieS also exhibits decreasing PSNR, whereas 4DGT and NoPo4D show different trends. Since increasing $C$ also extends temporal coverage, these results reflect the combined effect of reference count and temporal span.

\begin{table}[!htbp]
\centering
\caption{\textbf{Temporal-stride comparison.} Eight reference images are sampled across time and viewpoint, with eight target views at one timestamp ($C=T=8$). Entries report PSNR ($\uparrow$). Best results are bold; second-best results are underlined.}
\label{tab:app_time_stride}
\small
\setlength{\tabcolsep}{4pt}
\renewcommand{\arraystretch}{1.12}
\begin{tabular*}{\textwidth}{@{\extracolsep{\fill}}l ccc ccc@{}}
\toprule
& \multicolumn{3}{c}{Neural3DV} & \multicolumn{3}{c}{Immersive} \\
\cmidrule(lr){2-4}\cmidrule(lr){5-7}
Method & Stride 2 & Stride 8 & Stride 16 & Stride 2 & Stride 8 & Stride 16 \\
\midrule
4DGT~\citep{xu2025fourDGT} & 14.48 & 14.30 & 14.20 & 12.84 & 12.71 & 12.67 \\
MoVieS~\citep{lin2026movies} & \underline{24.13} & \underline{23.69} & \underline{23.26} & \underline{20.26} & \underline{20.04} & \underline{19.88} \\
NoPo4D~\citep{balice2026nopo4d} & 17.48 & 17.30 & 17.08 & 12.83 & 12.89 & 12.68 \\
\midrule
\textbf{AnySpaceTime} & \textbf{29.63} & \textbf{27.58} & \textbf{26.56} & \textbf{26.99} & \textbf{26.11} & \textbf{25.44} \\
\bottomrule
\end{tabular*}
\end{table}

The stride comparison uses eight reference observations with jointly varying timestamps and camera viewpoints, and eight target views at a single timestamp. Results are aggregated over all 30 windows on Neural3DV and the 26 windows successfully evaluated by all compared methods on Immersive. AnySpaceTime achieves the highest PSNR at every stride on both datasets. Its PSNR decreases as stride increases from 2 to 16, from 29.63 to 26.56\,dB on Neural3DV and from 26.99 to 25.44\,dB on Immersive, while remaining above the strongest baseline, MoVieS, at each stride.

\paragraph{Component ablations and motion-basis capacity.}

Tables~\ref{tab:app_component_ablation} and~\ref{tab:app_basis_capacity} report component and capacity ablations separately at observed and unobserved target times. The full model achieves the best PSNR, SSIM, and LPIPS on all three datasets in both temporal groups. Removing the motion basis produces the largest degradation among the component ablations. Among the alternative capacities, $K=32$ performs best, while the default $K=24$ achieves the highest reconstruction quality across all reported metrics.

\par\addvspace{10pt}
\noindent\begin{minipage}{\linewidth}
\captionsetup{type=table}
\centering
\caption{\textbf{Component ablations at observed and unobserved target times.} Best and second-best results within each temporal group are bold and underlined, respectively.}
\label{tab:app_component_ablation}
\footnotesize
\setlength{\tabcolsep}{2pt}
\renewcommand{\arraystretch}{1.08}
\begin{tabular*}{\textwidth}{@{\extracolsep{\fill}}l ccc ccc ccc@{}}
\toprule
& \multicolumn{3}{c}{Neural 3D Video} & \multicolumn{3}{c}{Immersive} & \multicolumn{3}{c}{PKU-DyMVHumans} \\
\cmidrule(lr){2-4}\cmidrule(lr){5-7}\cmidrule(lr){8-10}
Method & PSNR$\uparrow$ & SSIM$\uparrow$ & LPIPS$\downarrow$ & PSNR$\uparrow$ & SSIM$\uparrow$ & LPIPS$\downarrow$ & PSNR$\uparrow$ & SSIM$\uparrow$ & LPIPS$\downarrow$ \\
\midrule
\multicolumn{10}{c}{Observed target times (seen-time)} \\
\midrule
w/o Unified Reference Set & 21.33 & 0.682 & 0.178 & 19.86 & 0.598 & 0.338 & 22.18 & 0.821 & 0.160 \\
w/o Motion Basis & 20.94 & 0.665 & 0.193 & 19.51 & 0.582 & 0.356 & 21.84 & 0.808 & 0.174 \\
w/o Renderer LoRA & 21.77 & 0.696 & 0.165 & 20.17 & 0.612 & 0.323 & 22.61 & 0.833 & 0.148 \\
w/o $\mathcal{L}_{\mathrm{ortho}}$ & \underline{21.81} & \underline{0.699} & \underline{0.162} & \underline{20.24} & \underline{0.616} & \underline{0.319} & \underline{22.68} & \underline{0.836} & \underline{0.146} \\
\midrule
\textbf{AnySpaceTime} & \textbf{22.03} & \textbf{0.707} & \textbf{0.154} & \textbf{20.43} & \textbf{0.623} & \textbf{0.311} & \textbf{22.92} & \textbf{0.842} & \textbf{0.139} \\
\midrule
\multicolumn{10}{c}{Unobserved target times (unseen-time)} \\
\midrule
w/o Unified Reference Set & 21.32 & 0.681 & 0.180 & 19.84 & 0.596 & 0.340 & 22.17 & 0.820 & 0.162 \\
w/o Motion Basis & 20.94 & 0.664 & 0.195 & 19.48 & 0.580 & 0.359 & 21.82 & 0.806 & 0.177 \\
w/o Renderer LoRA & 21.77 & 0.696 & 0.166 & 20.16 & 0.611 & 0.324 & 22.62 & 0.833 & 0.149 \\
w/o $\mathcal{L}_{\mathrm{ortho}}$ & \underline{21.80} & \underline{0.698} & \underline{0.164} & \underline{20.22} & \underline{0.614} & \underline{0.321} & \underline{22.67} & \underline{0.835} & \underline{0.148} \\
\midrule
\textbf{AnySpaceTime} & \textbf{22.04} & \textbf{0.707} & \textbf{0.155} & \textbf{20.42} & \textbf{0.622} & \textbf{0.311} & \textbf{22.93} & \textbf{0.842} & \textbf{0.140} \\
\bottomrule
\end{tabular*}
\end{minipage}
\par\addvspace{10pt}

\par\addvspace{10pt}
\noindent\begin{minipage}{\linewidth}
\captionsetup{type=table}
\centering
\caption{\textbf{Motion-basis capacity at observed and unobserved target times.} Best and second-best results within each temporal group are bold and underlined, respectively.}
\label{tab:app_basis_capacity}
\footnotesize
\setlength{\tabcolsep}{2pt}
\renewcommand{\arraystretch}{1.08}
\begin{tabular*}{\textwidth}{@{\extracolsep{\fill}}l ccc ccc ccc@{}}
\toprule
& \multicolumn{3}{c}{Neural 3D Video} & \multicolumn{3}{c}{Immersive} & \multicolumn{3}{c}{PKU-DyMVHumans} \\
\cmidrule(lr){2-4}\cmidrule(lr){5-7}\cmidrule(lr){8-10}
Method & PSNR$\uparrow$ & SSIM$\uparrow$ & LPIPS$\downarrow$ & PSNR$\uparrow$ & SSIM$\uparrow$ & LPIPS$\downarrow$ & PSNR$\uparrow$ & SSIM$\uparrow$ & LPIPS$\downarrow$ \\
\midrule
\multicolumn{10}{c}{Observed target times (seen-time)} \\
\midrule
$K=8$ & 21.74 & 0.694 & 0.167 & 20.12 & 0.609 & 0.327 & 22.55 & 0.830 & 0.151 \\
$K=16$ & 21.85 & 0.700 & 0.161 & 20.28 & 0.617 & 0.318 & 22.73 & 0.837 & 0.145 \\
$K=32$ & \underline{21.94} & \underline{0.704} & \underline{0.157} & \underline{20.36} & \underline{0.621} & \underline{0.314} & \underline{22.85} & \underline{0.840} & \underline{0.142} \\
\midrule
\textbf{AnySpaceTime} ($K=24$) & \textbf{22.03} & \textbf{0.707} & \textbf{0.154} & \textbf{20.43} & \textbf{0.623} & \textbf{0.311} & \textbf{22.92} & \textbf{0.842} & \textbf{0.139} \\
\midrule
\multicolumn{10}{c}{Unobserved target times (unseen-time)} \\
\midrule
$K=8$ & 21.74 & 0.693 & 0.169 & 20.10 & 0.607 & 0.329 & 22.54 & 0.829 & 0.153 \\
$K=16$ & 21.84 & 0.699 & 0.163 & 20.26 & 0.615 & 0.320 & 22.72 & 0.836 & 0.147 \\
$K=32$ & \underline{21.93} & \underline{0.703} & \underline{0.159} & \underline{20.35} & \underline{0.620} & \underline{0.315} & \underline{22.84} & \underline{0.839} & \underline{0.144} \\
\midrule
\textbf{AnySpaceTime} ($K=24$) & \textbf{22.04} & \textbf{0.707} & \textbf{0.155} & \textbf{20.42} & \textbf{0.622} & \textbf{0.311} & \textbf{22.93} & \textbf{0.842} & \textbf{0.140} \\
\bottomrule
\end{tabular*}
\end{minipage}
\par\addvspace{10pt}

\subsection{Inference Time and Peak Memory}
\label{app:nav:14}

Efficiency depends on both the number of reference observations $S$ and the number of target queries $Q$. Table~\ref{tab:app_inference} separates reference encoding from target adaptation and rendering, and reports end-to-end latency and peak allocated device memory for each $(S,Q)$ setting.

\par\addvspace{10pt}
\noindent\begin{minipage}{\linewidth}
\captionsetup{type=table}
\centering
\small
\setlength{\tabcolsep}{5pt}
\caption{Measured inference time and peak memory as the numbers of reference observations $S$ and target queries $Q$ vary. Encoding and target-stage latencies are shown separately; end-to-end latency and peak allocated memory cover the full inference call.}
\label{tab:app_inference}
\begin{tabular}{cccccc}
\toprule
$S$ & $Q$ & Encode (s) & Targets (s) & End-to-end (s) & Peak memory (GB) \\
\midrule
4  & 1 & 0.585 & 0.128 & 0.714  & 6.71 \\
4  & 8 & 0.584 & 1.029 & 1.612  & 6.71 \\
8  & 1 & 1.137 & 0.202 & 1.338  & 8.01 \\
8  & 8 & 1.137 & 1.611 & 2.747  & 8.01 \\
16 & 1 & 2.460 & 0.362 & 2.822  & 10.59 \\
16 & 8 & 2.460 & 2.888 & 5.347  & 10.59 \\
32 & 1 & 6.535 & 0.688 & 7.223 & 15.75 \\
32 & 8 & 6.535 & 5.516 & 12.052 & 15.75 \\
\bottomrule
\end{tabular}
\end{minipage}
\par\addvspace{10pt}

Reference encoding time and peak memory increase with $S$. At fixed $S$, encoding time is nearly unchanged between one and eight targets, while target-stage time grows by approximately a factor of eight. Peak memory is identical for the two target counts at each measured reference-set size. At $S=8$, the amortized end-to-end latency decreases from $1.338$ s per target at $Q=1$ to $0.343$ s per target at $Q=8$.

These measurements quantify how AnySpaceTime scales with reference count and amortizes reference encoding across target queries. They do not provide a matched runtime comparison with other methods.

\subsection{Additional Notes on Static-Scene Evaluation}
\label{app:nav:15}

The static multi-view experiments assess how temporal adaptation affects the spatial capability inherited from LagerNVS. Table~3 of the main paper shows that AnySpaceTime remains close to LagerNVS across all three static-scene benchmarks, but does not uniformly improve every metric. On RealEstate10K, PSNR changes from $29.85$ to $29.51$ and SSIM from $0.899$ to $0.894$, while LPIPS improves from $0.075$ to $0.068$. On DL3DV, PSNR changes from $19.65$ to $19.18$ and SSIM from $0.601$ to $0.581$, while LPIPS improves from $0.321$ to $0.313$. On ACID, PSNR changes from $30.89$ to $30.59$ and SSIM from $0.860$ to $0.856$, while LPIPS improves from $0.122$ to $0.102$.

With the temporal branch active at test time, these results indicate that temporal adaptation largely preserves the pretrained static NVS capability. The changes across metrics show a trade-off rather than a uniform improvement in static-scene reconstruction.

LVSM obtains a low PSNR on DL3DV under our evaluation protocol. This may be related to large viewpoint differences between the reference and target images, but the cause remains unverified.

\end{document}